\pdfoutput=1
\documentclass{article}
\usepackage{iclr2027_conference,times}
\iclrfinalcopy
\usepackage{booktabs}
\usepackage{amsmath}
\usepackage{amssymb}
\usepackage[hidelinks]{hyperref}
\usepackage{url}
\usepackage{tabularx}
\usepackage{graphicx}
\usepackage{placeins}
\usepackage{tikz}
\usetikzlibrary{arrows.meta,positioning,calc}
\usepackage{xcolor}

\hypersetup{
  pdftitle={Go-MLLM-Bench: Perception, Decisions, and State Updates in 19x19 Go},
  pdfauthor={Jiaqing Xie, Ziheng Chi, Shifan Zhao}
}

\title{Go-MLLM-Bench: Perception, Decisions,\\
and State Updates in 19$\times$19 Go}

\author{Jiaqing Xie\\
Fudan University\\
{\small\href{mailto:26113050148@m.fudan.edu.cn}{\texttt{26113050148@m.fudan.edu.cn}}}
\And
Ziheng Chi\\
ETH Zurich\\
{\small\href{mailto:zihchi@ethz.ch}{\texttt{zihchi@ethz.ch}}}
\And
Shifan Zhao\\
Tongji University\\
{\small\href{mailto:zdaisy1022@gmail.com}{\texttt{zdaisy1022@gmail.com}}}}

\date{}

\begin{document}
\maketitle
\suppressfloats[t]
\begin{abstract}
Multimodal models are increasingly expected to act on what they see, but
reading a scene, choosing an action from it and updating it after the action
are different skills that one success rate mixes together. We introduce
Go-MLLM-Bench, which pairs images, exact board matrices and move histories
for 300 positions from distinct games of 19$\times$19 Go. We score board
reading and move prediction on these positions and test board updates on
separate games. We also release nested
training cohorts from disjoint games with board, engine and mixed targets.
Across three seeds, joint supervision improves board reconstruction
without a consistent gain in move agreement over a token-matched control.
On six tracking games, a fine-tuned model reads 65 of 66 images exactly
but makes no exact updates in 60 attempts, even with the true previous
board and a decoder that enforces valid output. Handing the update to
a rule engine, starting from the model's own reading, recovers every state.
Models can locate a salient mark yet miss stones elsewhere. On the tracking
sequences, copying the previous board yields 98.92\% cell accuracy. Legal-move decoding extends play,
but all 40 such episodes reach the 1,200-second limit. These findings show why
benchmarks should score reading, decisions and updates separately.
Code and data are available at
\url{https://github.com/jiaqingxie/go-mllm-bench} and
\url{https://huggingface.co/datasets/jiaxie/go-mllm-bench}.
\end{abstract}

\section{Introduction}\label{sec:intro}
Multimodal large language models are evaluated on visual reasoning and
broad multimodal
knowledge~\citep{johnson2017clevr,hudson2019gqa,liu2023mmbench,yue2024mmmu},
on fine visual detail~\citep{tong2024eyes,rahmanzadehgervi2024blind}, and
increasingly as agents that act in
environments~\citep{shridhar2021alfworld,liu2024agentbench,liu2024visualagentbench,yang2025embodiedbench}.
Games add verifiable rules and outcomes, and recent work studies expert
supervision, visual game abilities and complete
play~\citep{ma2026logos,wang2025playground,ouyang2026gameworld,kolasani2025llmchess,gao2026gobench}.

A model that reads a scene correctly may still choose badly from it, or fail
to update it after an action. Reading a state, choosing an action and
updating the state are separate requirements. A model may locate a
conspicuous mark without recovering the rest of the scene, reconstruct the
scene without using it for a decision, or copy almost every cell of a state
while getting every changed cell wrong. One success rate cannot tell these
failures apart.

\begin{figure}[t]
\centering
\resizebox{\linewidth}{!}{
\definecolor{acc}{HTML}{2A78D6}
\definecolor{org}{HTML}{EB6834}
\definecolor{aqua}{HTML}{1BAF7A}
\definecolor{inkone}{HTML}{0B0B0B}
\definecolor{inktwo}{HTML}{52514E}
\definecolor{rulegray}{HTML}{C9C8C3}
\definecolor{panel}{HTML}{F5F4F0}
\definecolor{boardpaper}{HTML}{ECDCB8}
\begin{tikzpicture}[x=1cm,y=1cm,>={Stealth[length=4pt,width=4pt]},
 font=\sffamily\scriptsize,
 box/.style={draw=none,fill=panel,rounded corners=4pt},
 ttl/.style={anchor=north west,inner sep=0pt,font=\sffamily\bfseries\footnotesize},
 sub/.style={inner sep=0pt,text=inktwo},
 pill/.style={draw=#1,fill=#1!10,line width=.6pt,rounded corners=2.5pt,
  minimum width=2.25cm,minimum height=.58cm,inner sep=1pt,align=center},
 end/.style={anchor=west,inner sep=0pt,align=left},
 flow/.style={->,line width=.9pt,color=inktwo},
 link/.style={->,line width=.6pt,color=inktwo,dash pattern=on 2pt off 1.5pt}]
\path[use as bounding box] (0,0) rectangle (13.97,5.65);

\fill[box] (0,2.0) rectangle (4.95,5.65);
\node[ttl] at (.18,5.47) {1\enspace One state, three views};
\node[sub,anchor=north west] at (.18,5.1) {300 positions from 300 human games};
\begin{scope}[shift={(.24,2.72)},scale=1.1]
 \input{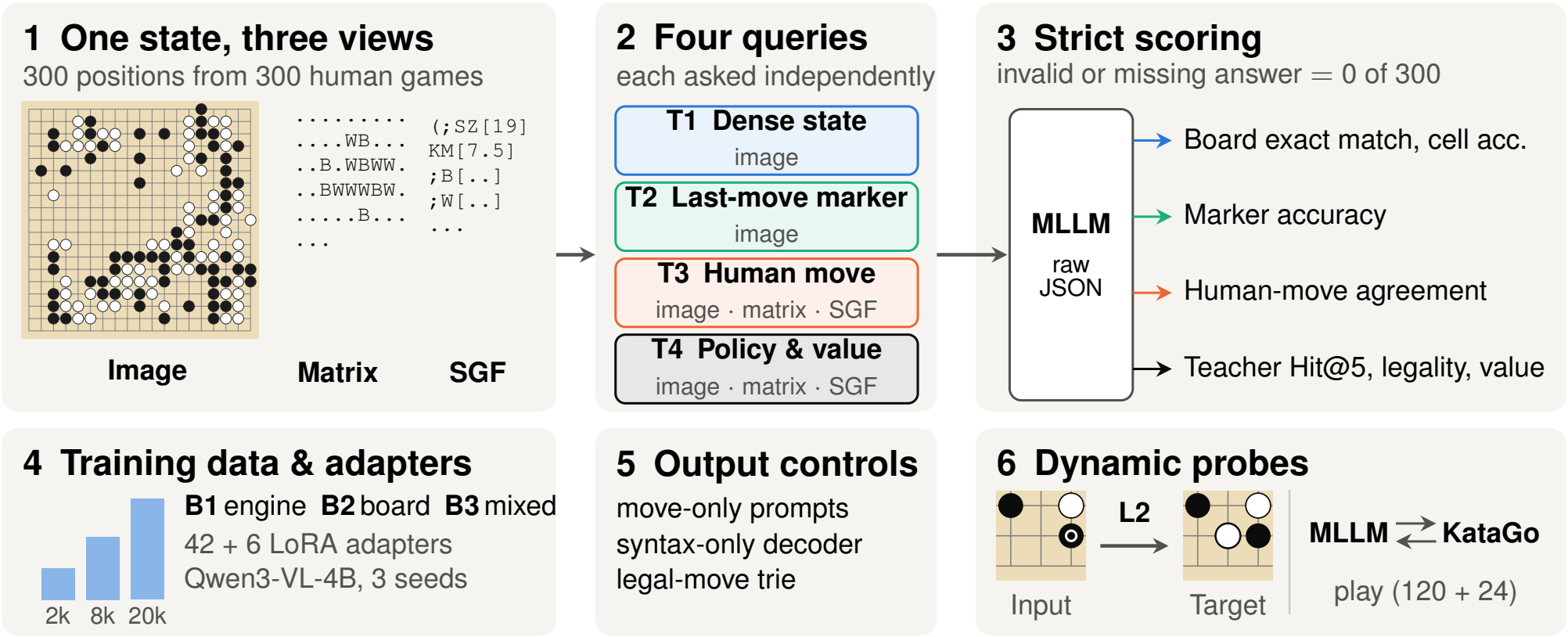}
\end{scope}
\node[inner sep=0pt,align=left,font=\ttfamily\fontsize{5.4}{6.3}\selectfont,anchor=north west]
 at (2.6,4.62) {.........\\....WB...\\..B.WBWW.\\..BWWWBW.\\.....B...\\\ldots};
\node[inner sep=0pt,align=left,font=\ttfamily\fontsize{5.4}{6.3}\selectfont,anchor=north west]
 at (3.8,4.62) {(;SZ[19]\\KM[7.5]\\;B[..]\\;W[..]\\\ldots};
\node[font=\sffamily\bfseries\scriptsize] at (1.3,2.35) {Image};
\node[font=\sffamily\bfseries\scriptsize] at (3.0,2.35) {Matrix};
\node[font=\sffamily\bfseries\scriptsize] at (4.25,2.35) {SGF};

\fill[box] (5.3,2.0) rectangle (8.35,5.65);
\node[ttl] at (5.48,5.47) {2\enspace Four queries};
\node[sub,anchor=north west] at (5.48,5.1) {each asked independently};
\foreach \y/\c/\t/\i in {4.42/acc/{T1\enspace Dense state}/{image},
 3.74/aqua/{T2\enspace Last-move marker}/{image},
 3.06/org/{T3\enspace Human move}/{image $\cdot$ matrix $\cdot$ SGF},
 2.38/inkone/{T4\enspace Policy \& value}/{image $\cdot$ matrix $\cdot$ SGF}}{
 \node[pill=\c,minimum width=2.7cm] at (6.83,\y) {\textbf{\t}\\[1pt]{\tiny\color{inktwo}\i}};}
\draw[flow] (4.95,3.4)--(5.3,3.4);

\fill[box] (8.7,2.0) rectangle (13.97,5.65);
\node[ttl] at (8.88,5.47) {3\enspace Strict scoring};
\node[draw=inktwo,line width=.6pt,rounded corners=3pt,fill=white,
 minimum width=1.1cm,minimum height=2.6cm,align=center,font=\sffamily\bfseries\scriptsize]
 (m) at (9.55,3.4) {MLLM\\[2pt]{\mdseries\tiny raw}\\[-2pt]{\mdseries\tiny JSON}};
\draw[flow] (8.35,3.4)--(8.98,3.4);
\foreach \y/\c/\t in {4.42/acc/{Board exact match, cell acc.},
 3.74/aqua/{Marker accuracy},
 3.06/org/{Human-move agreement},
 2.38/inkone/{Teacher Hit@5, legality, value}}{
 \draw[->,line width=.6pt,color=\c] (10.1,\y)--(10.45,\y);
 \node[end] at (10.55,\y) {\t};}
\node[sub,anchor=north west,align=left] at (8.88,5.12)
 {invalid or missing answer $=$ 0 of 300};

\foreach \x/\w/\n/\t in {0/4.95/4/Controlled training,
 5.3/3.05/5/Output controls,8.7/5.27/6/Dynamic probes}
 \fill[box] (\x,0) rectangle (\x+\w,1.85);
\node[ttl] at (.18,1.67) {4\enspace Training data \& adapters};
\node[ttl] at (5.48,1.67) {5\enspace Output controls};
\node[ttl] at (8.88,1.67) {6\enspace Dynamic probes};

\foreach \x/\h/\t in {.35/.28/2k,.75/.56/8k,1.15/.9/20k}{
 \fill[acc!55] (\x,.32) rectangle (\x+.3,.32+\h);
 \node[sub,font=\sffamily\tiny] at (\x+.15,.18) {\t};}
\node[end] at (1.62,1.14) {\textbf{B1}\,engine\enspace\textbf{B2}\,board\enspace\textbf{B3}\,mixed};
\node[sub,anchor=west] at (1.62,.8) {42 + 6 LoRA adapters};
\node[sub,anchor=west] at (1.62,.5) {Qwen3-VL-4B, 3 seeds};

\node[end] at (5.48,1.12) {move-only prompts};
\node[end] at (5.48,.8) {syntax-only decoder};
\node[end] at (5.48,.48) {legal-move trie};

\foreach \x in {9.28,10.95}{
 \begin{scope}[shift={(\x,.89)}]
  \fill[boardpaper] (-.4,-.4) rectangle (.4,.4);
  \foreach \i in {-.27,0,.27}{
   \draw[inktwo!75,line width=.3pt] (\i,-.27)--(\i,.4);
   \draw[inktwo!75,line width=.3pt] (-.4,\i)--(.4,\i);}
  \fill[inkone] (-.27,.27) circle (.111);
  \draw[inkone,fill=white,line width=.35pt] (.27,.27) circle (.111);
  \fill[inkone] (.27,0) circle (.111);
 \end{scope}}
\draw[white,line width=.6pt] (9.55,.89) circle (.046);
\draw[inkone,fill=white,line width=.5pt] (10.95,.89) circle (.111);
\node[inner sep=0pt,font=\sffamily\bfseries\scriptsize] at (10.115,1.10) {L2};
\draw[flow] (9.81,.80)--(10.42,.80);
\node[sub] at (9.28,.25) {Input};
\node[sub] at (10.95,.25) {Target};
\draw[rulegray,line width=.5pt] (11.50,.19)--(11.50,1.30);
\node[font=\sffamily\bfseries\scriptsize] at (12.03,.92) {MLLM};
\node[font=\sffamily\bfseries\scriptsize] at (13.30,.92) {KataGo};
\draw[flow,line width=.6pt] (12.45,1.00)--(12.81,1.00);
\draw[flow,line width=.6pt] (12.81,.84)--(12.45,.84);
\node[sub] at (12.72,.38) {play (120 + 24)};

\end{tikzpicture}}
\caption{\textbf{Go-MLLM-Bench.} \emph{Read the board.} Exact reconstruction
requires all 361 intersections to match (T1). The ring in panel 6 marks
Black's last move at M2 (T2). \emph{Choose a move.} White played L2 (T3),
one of KataGo's four candidates for Hit@5 (T4). \emph{Update the board.}
Given that move, the target adds a white stone at L2 and leaves the other
360 intersections unchanged. Panel 6 shows a crop of this position.
We score 60 tracking transitions and 840 update windows on separate games.}
\label{fig:overview}
\end{figure}

Go-MLLM-Bench centers on one position and three questions: \emph{Which
stones are on the board? Which move would you play next? After a given move,
what should the board look like?} Go offers an exact board, recorded human
moves, executable rules and a strong engine, KataGo~\citep{wu2019katago}.
Each of 300 positions from distinct human games is shown as an image, an
exact matrix or its move history, letting us test what changes when the
true board is given (Figures~\ref{fig:overview}, \ref{fig:teaser}). Four
static tasks cover board reading, last-move localization, human-move
prediction and engine agreement (whether the move is among KataGo's top
candidates). Because single-position answers can hide drift across turns,
separate probes outside the 300-position benchmark test repeated updates
and closed-loop play. Invalid answers always count as failures.

In our experiments, better board reading does not reliably translate
into better move choices or more accurate state updates.
A fine-tuned Qwen3-VL-4B reads 65 of 66 tracking images exactly, yet produces
none of 60 updates exactly, even from the true previous board with a decoder
that forces valid output. A rule engine applying the moves to the model's
own readings recovers all 60 states. In our main comparison, two adapters
start from the same Qwen3-VL-4B checkpoint under a matched budget of target
tokens, one trained on board descriptions plus engine moves and the other on
engine moves alone. Joint training lifts exact board reading from zero to
most positions, with no consistent advantage in Hit@5 over the engine-only
control across three seeds. The strongest baseline finds every last-move marker yet reconstructs
almost no whole board.

\paragraph{Scope.} Claims concern observable behavior under the stated
prompts and interfaces; closed-loop non-completion is shown for the local
checkpoints and a bounded gateway probe, not MLLMs in general. Training data
use one renderer and finite-search labels; three-seed replication, direct
update training and larger panels are in Section~\ref{sec:rebuttal-main}.
The primary benchmark is excluded from training and checkpoint selection
but was seen during development, and pretraining overlap is unknown, so it
is not a blind test. We do not restate these limits below.

Our contributions are threefold.
\begin{itemize}\setlength{\itemsep}{1pt}
\item \textbf{Benchmark.} Go-MLLM-Bench pairs visual and symbolic access to
the same 300 states (plus 1,000-game, style, update and rule panels) with
exact board and legal-move checks and strict scoring.
\item \textbf{Training data and a controlled study.} Nested cohorts from
disjoint games with board, engine, mixed and update targets, and 48 LoRA
adapters trained on them, test whether board reading is learnable and
whether it transfers.
\item \textbf{Interface controls.} Matched prompt and decoding controls
separate output format from correct decisions and updates.
\end{itemize}

\section{Related Work}
\label{sec:related}
\paragraph{Multimodal evaluation.}
CLEVR and GQA isolate visual reasoning skills~\citep{johnson2017clevr,hudson2019gqa},
while MMBench and MMMU assess broad multimodal performance~\citep{liu2023mmbench,yue2024mmmu}.
MMVP and BlindTest expose failures in fine visual detail~\citep{tong2024eyes,rahmanzadehgervi2024blind}.
Go-MLLM-Bench instead requires every intersection of a dense state and scores
it against an exact matrix.

\paragraph{State representations and world models.}
World models connect representation, dynamics and control~\citep{ha2018worldmodels,schrittwieser2020muzero}, and Othello and automata studies investigate learned state representations and
tracking algorithms~\citep{li2023othello,liu2023automata}. We measure behavior, not internal world models.

\paragraph{Interactive and game benchmarks.}
ALFWorld, AgentBench, VisualAgentBench and EmbodiedBench assess interaction
across broader environments~\citep{shridhar2021alfworld,liu2024agentbench,liu2024visualagentbench,yang2025embodiedbench}.
Within games, LoGos uses expert Go supervision, Playground decomposes visual
game abilities, and GameWorld and LLM Chess study verifiable
play~\citep{ma2026logos,wang2025playground,ouyang2026gameworld,kolasani2025llmchess}.
GoBench~\citep{gao2026gobench} evaluates complete 9$\times$9 games with
symbolic boards and authoritative legal-move lists, using KataGo Elo anchors.
We instead use 19$\times$19 boards and test visual board reading and
board updates separately from play.

\section{Go-MLLM-Bench}
\label{sec:benchmark}\label{sec:s-benchmark}
\begin{figure}[t]
\centering\includegraphics[width=\linewidth]{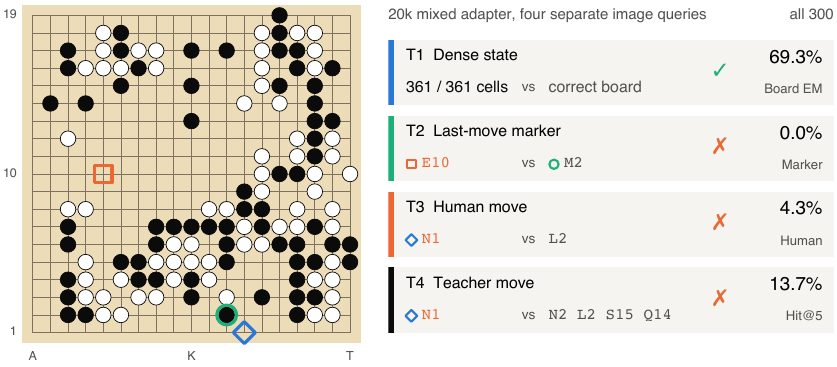}
\caption{\textbf{One position, four separate queries.} Saved image-input
answers of the 20k mixed adapter on the first benchmark position. It
reproduces all 361 occupancies but names the wrong last-move marker
(square, with the true last move circled) and misses the recorded human move and
the teacher candidates with its move N1 (diamond). The right column gives the same adapter's scores on all 300 positions (Table~\ref{tab:adapted300}). Symbols annotate
the redrawn board and are absent from the model input.}
\label{fig:teaser}\label{fig:s-task-qa}\label{fig:pipeline}
\end{figure}

\subsection{Tasks and inputs}
Each position can be asked about as a picture, as a matrix or as a game
record. We write a Go state as $s=(B,t,H,k,r)$ with occupancy, side to play,
move history, komi (White's compensation points) and rules. SGF is the standard
text record of a game's moves. A stone or group with no adjacent empty point is
captured and removed; ko rules forbid moves that repeat an earlier board; a
player may pass instead of placing a stone, and two passes end the game. Every benchmark position has a
768$\times$768 image, an exact occupancy matrix and an SGF prefix. Four tasks
give eight conditions, $1+1+3+3$ (Figure~\ref{fig:overview}), and each is a
separate query, so a board reading is never fed into a later task
(Figure~\ref{fig:teaser}).

T1 asks for the whole board as 19 strings of 19 characters over
$\{\texttt{B},\texttt{W},\texttt{.}\}$. T2 asks for the coordinate of the
last-move marker, which the prompt does not reveal. Coordinates use A--T
without I and rows 1--19 from the bottom. T3 asks for the recorded human
move. T4 asks for four fields from a fixed KataGo
reference~\citep{wu2019katago}, namely best move, candidates, Black win
probability and score lead. Human and engine best moves agree on only
136/300 positions, so T3 and T4 are different targets.

For T3 and T4 every input carries the same side, rules, komi, last move and
repetition constraints. The matrix removes the need to read the image, and
SGF adds the history up to the queried state. Switching from image to matrix
therefore changes the whole interface, not only the vision encoder. Models
answer directly, and no chain-of-thought is requested or graded.

\subsection{Scoring}
An answer counts only if it is exactly valid. Responses must be raw JSON
matching the task schema. Prose, Markdown fences, extra keys, wrong board
sizes and nonfinite numbers fail, and we never repair an answer. For a
validity indicator $g_i$ and $N=300$,
\begin{equation}
\mathrm{BoardEM}=\frac1N\sum_i g_i\mathbf1[\widehat B_i=B_i],\qquad
\mathrm{CellAcc}=\frac1{361N}\sum_i g_i\sum_{u=1}^{361}
\mathbf1[\widehat B_{iu}=B_{iu}].
\end{equation}
One wrong intersection fails BoardEM, and invalid boards get no cell
credit.

Teacher Hit@5 asks whether the model's \texttt{best\_move} is in the
engine's candidate list, which holds one to five moves (five on 182/300
positions). Legality is checked by replaying the full history with
positional superko. Missing and invalid answers stay in every
denominator. Value errors are measured on valid T4 answers and compared with
a constant guess on the same positions. A uniformly random legal move
would reach 1.95\% Hit@5 and 0.47\% human agreement.

\subsection{Data}
The 300 positions come from 300 distinct public-domain human games in Joe's
Go Database~\citep{jgdb}. They are balanced across opening, middle and late
play (100 each) and side to play (150 each), and hold 20 to 254 stones.
All use one renderer, Tromp--Taylor rules, komi 7.5 and 64-visit KataGo
labels. Training games and states are disjoint from the benchmark.
Appendix~\ref{app:data-details} documents sampling, audits and
exclusions~\citep{gebru2021datasheets}.

\section{Experimental Setup}
\label{sec:setup}
\begin{table}[t]
\centering\small\setlength{\tabcolsep}{4pt}
\begin{tabularx}{\linewidth}{@{}lX@{}}
\toprule
Name & Meaning \\
\midrule
\multicolumn{2}{@{}l}{\emph{Training arms} (Qwen3-VL-4B, LoRA, nested 2k/8k/20k game cohorts, seed 42; seeds 43/44 in Sec.~\ref{sec:rebuttal-main})} \\
Board-only (B2) & trained to output the board (T1) \\
Engine (B1-E/U/T) & trained on engine answers (T4), matched to the mixed arm in engine examples (E), optimizer updates (U) or supervised tokens (T, the \emph{token control}, 8k/20k only) \\
Mixed (B3) & trained on board and engine answers; ``mixed model'' means 20k B3 \\
\midrule
\multicolumn{2}{@{}l}{\emph{Tracking conditions} (6 games, 66 images, 60 transitions)} \\
Fresh reading & reconstruct the board from each new image \\
Neural carry & update the model's own previous board with the supplied move \\
True-state reset & replace the previous board with the truth every 1, 5 or 10 steps \\
Rule carry & a rule engine replays the moves from the model's first reading \\
\midrule
\multicolumn{2}{@{}l}{\emph{Metrics} (percent of 300 unless counts are given)} \\
Board EM / Cell & whole board exactly right / fraction of correct intersections \\
Marker / Human & last-move coordinate correct / recorded human move matched \\
Hit@5 / Legal & best move among the engine's candidates / best move legal \\
Changed points & correct intersections among the 233 whose occupancy changes \\
\bottomrule
\end{tabularx}
\caption{\textbf{Names used in the results.} Four arms at 2k and five at
8k/20k give 14 adapters (Appendix~\ref{sec:study-design}).}
\label{tab:names}
\end{table}

\paragraph{Models.}
We test seven baselines under one fixed protocol. Four are local checkpoints
from Qwen3-VL~\citep{bai2025qwen3vl} and InternVL3.5~\citep{wang2025internvl35},
run with greedy BF16 decoding and limits of 1,024 tokens for boards, 256 for
moves and 512 for T4. Three are gateway models, whose provider compute is
not equalized (Appendix~\ref{app:data-details}). Paired intervals resample
source games.

\paragraph{Controlled training.}
The training study asks whether board reading can be taught and whether it
then helps moves. Table~\ref{tab:names} lists the 14 controlled adapters:
LoRA~\citep{hu2022lora} low-rank weight updates trained from the same base
model whose arms differ only in their training targets and matched budget. All share one checkpoint rule and keep the
vision encoder frozen. No single engine arm matches all compute quantities,
so we report all three.

\paragraph{Output controls.}
Three controls test whether output format explains the failures. On all 300
games the base, mixed and 20k token-control models are queried afresh with
full T4, a single \texttt{best\_move} field with the example, or that field
without the example (8,100 responses). For tracking, all 60 true-state
updates are rerun with a decoder that only forces 19 rows of 19 valid
characters and knows nothing about the correct board. In play, a move-only
prompt is paired with raw decoding, a trie over coordinates and PASS, or a
trie over legal moves.

\paragraph{Dynamic probes.}
Tracking gives the model every intervening move across six disjoint games
(Table~\ref{tab:names}). In closed-loop play, the base, mixed and 20k
token-control models face 64-visit KataGo from five starts, with both
colors and four access modes (vision, legality feedback, rule-maintained
state and oracle state). Each of the 120 episodes allows 120 plies and 600
seconds, and full-history replay checks every accepted move.

\section{Results}
\label{sec:results}
\subsection{Finding a mark is not reading the board}
\label{sec:s-static}
Gemini and Terra locate 300 and 261 of 300 last-move markers, respectively
(Table~\ref{tab:s-leaderboard}, Figure~\ref{fig:s-perception}a).
Only 133 Gemini and 115 Terra responses meet the board schema.
Even among these valid outputs, just 4/133 and 17/115 boards are exact.
None of the four local baselines reconstructs a full board correctly.

\begin{table}[t]
\centering\small\setlength{\tabcolsep}{3pt}
\begin{tabular}{lrrrrrrr}
\toprule
Model & Board EM & Cell & Marker & Human & Hit@5 & Legal & WR MAE \\
\midrule
Qwen3-VL-4B & 0.0 & 5.0 & 3.3 & 0.0 & 1.3 & 27.7 & 35.8 \\
Qwen3-VL-8B & 0.0 & 0.6 & 0.3 & 0.0 & 1.3 & 27.7 & 35.8 \\
InternVL3.5-4B & 0.0 & 3.6 & 6.3 & 0.0 & 0.0 & 26.3 & 34.9 \\
InternVL3.5-8B & 0.0 & 0.2 & 3.7 & 0.3 & 0.7 & 26.0 & 35.8 \\
Gemini 3.8 Flash$^{\dagger}$ & 1.3 & 38.5 & 100.0 & 23.7 & 31.0 & 96.0 & 37.7 \\
GPT-5.6 Terra & 5.7 & 36.5 & 87.0 & 8.3 & 11.0 & 85.7 & 35.7 \\
Qwen3.8-Flash & 0.0 & 3.2 & 70.7 & 2.3 & 2.0 & 45.0 & 36.8 \\

\bottomrule
\end{tabular}
\caption{\textbf{Image-input endpoints on 300 games.} Accuracy and legality
are percentages, and missing or invalid outputs score zero. Cell accuracy is
unconditional. WR MAE is conditional probability error in percentage points
(lower is better), with valid coverage in Table~\ref{tab:value-baseline}.
$\dagger$ marks one missing Gemini T4 answer. The columns are not averaged.}
\label{tab:s-leaderboard}
\end{table}

A valid answer is not a correct one either. Qwen3-VL-4B copies the JSON
example on all 300 image T4 queries, so it is always schema-valid but hits
the teacher only 4/300 times, by coincidence. Prompt-example, shuffling and
processor checks are in Appendix~\ref{app:followup}.

\subsection{Board reading improves without a consistent gain in move agreement}
\begin{figure}[t]
\centering\includegraphics[width=\linewidth]{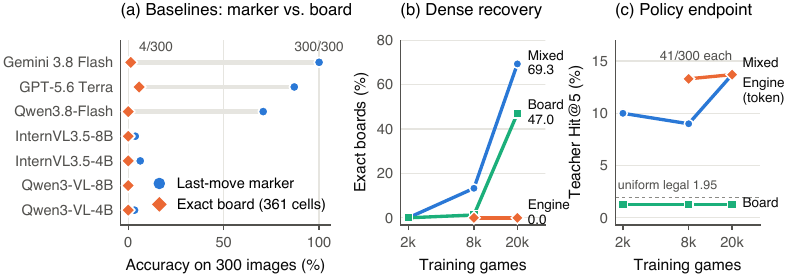}
\caption{\textbf{Dense recovery improves without an established policy gain
over the token control.} (a) Image-input baselines, marker localization
versus whole-board exact match (Table~\ref{tab:s-leaderboard}). (b, c)
Qwen3-VL-4B adapters on the same 300 images and original T4 contract, with all 14 checkpoints in Table~\ref{tab:adapted300}.}
\label{fig:s-perception}
\end{figure}

\begin{figure}[t]
\centering\includegraphics[width=\linewidth]{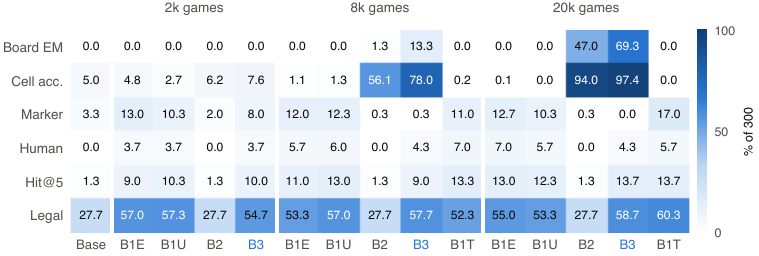}
\caption{\textbf{Each supervision target moves a different endpoint.}
Image-input scores of the base model and all 14 adapters on the 300
positions (Table~\ref{tab:adapted300}). Board-only supervision (B2) raises
reconstruction but leaves Hit@5 at the base level, engine supervision (B1)
raises Hit@5 and legality without any exact board, and the mixture (B3)
matches the token control on 20k Hit@5 for seed 42.}
\label{fig:adapter-heatmap}\label{fig:app-heatmap}
\end{figure}

Training teaches the model to read the board. At 20k the mixed model
reconstructs 208/300 boards exactly, against 141/300 for board-only
training and none for the base model (Figure~\ref{fig:s-perception}b,
Figure~\ref{fig:adapter-heatmap}). The benchmark can therefore register
real progress.

The gains depend on the training target (Figure~\ref{fig:adapter-heatmap}). Exact boards for the mixed arm
go from 0 to 40 to 208 across the 2k, 8k and 20k cohorts, and for
board-only training from 0 to 4 to 141. Cell accuracy hides how hard this
is, since the 20k mixed model gets 97.4\% of cells right but only 69.3\% of
whole boards. Board training does not teach last-move localization, as
every board-trained arm from 8k on finds at most 0.3\% of markers while the
engine arms find 10 to 17\%. Board-only Hit@5 stays at the base model's
1.3\% at every size.

At 20k with seed 42, the mixed model and the token control both
reach 41/300 teacher hits, a paired difference of
zero with 95\% interval $[-4.67,4.67]$ points
(Figure~\ref{fig:s-perception}c). On the 208 positions the mixed model
reads exactly, it gains 21 teacher hits over the token control and loses 21,
a descriptive split rather than a causal estimate. Feeding a fixed engine-trained policy the true board or the boards
predicted by the board-only and mixed models gives 13, 12 and 12 hits, so
even perfect reading helps little here
(Appendix~\ref{sec:state-policy-intervention}).

\paragraph{Visual transfer is narrow.}
The learned reading is tied to the training renderer. On stress probes the
mixed model rejects all 120 absent markers but localizes only 1/120 dots,
1/120 squares and 4/120 triangles. Switching to the gameplay renderer drops
exact boards from 85/120 to 0/120 (Figure~\ref{fig:app-repair}a,
Appendix~\ref{sec:visual-extension}).

\subsection{The true board gives no consistent gain in move agreement}
\label{sec:s-reason}
\begin{figure}[t]
\centering\includegraphics[width=\linewidth]{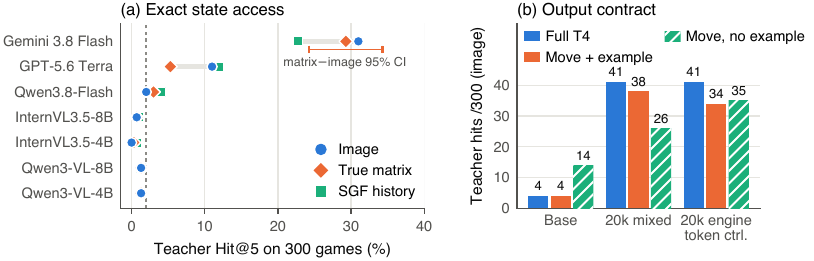}
\caption{\textbf{Neither exact state access nor a shorter output uniformly
improves decisions.} (a) Teacher Hit@5 under paired image, true-matrix
and SGF access, with the 1.95\% uniform-legal anchor dashed. SGF adds history,
so it is not an information-matched ablation. Paired intervals are in
Table~\ref{tab:s-modality}; Terra coverage is in Appendix~\ref{app:terra-coverage}. (b) Image-input teacher hits per newly generated arm. All have 300 valid answers except base move-only without example (293)
and mixed full T4 (295) (Appendix~\ref{app:static-format}).}
\label{fig:s-decisions}
\end{figure}

Replacing the image with the true matrix has different effects across
models. For Gemini, teacher Hit@5 moves from 31.0\% with images to 29.3\%
with matrices and 22.7\% with SGF (Figure~\ref{fig:s-decisions}a), a paired
matrix-minus-image difference of $-1.7$ points. For Terra, the corresponding
counts are 33, 16 and 36 out of 300, a matrix-minus-image difference of $-5.7$ points.
The local baselines stay at or below 1.3\% under every input, below the
1.95\% random-legal anchor. A correct board still has to be interpreted,
and the matrix interface is a new input format.

The paired intervals distinguish two cases (Table~\ref{tab:s-modality}).
Gemini's matrix-minus-image interval, $[-6.7,+3.3]$ points, contains zero,
and Terra's, $[-10.0,-1.7]$, lies entirely below zero, indicating a drop for Terra
with this matrix interface. SGF moves every other model by at most two points but lowers
Gemini to its weakest score, even though it adds the full history.

\begin{table}[t]
\centering\small\setlength{\tabcolsep}{4pt}
\begin{tabular}{lrrrr}
\toprule
Model & Image & Matrix & Matrix $-$ image [95\% interval] & SGF \\
\midrule
Qwen3-VL-4B & 1.3 & 1.3 & +0.0 [+0.0, +0.0] & 1.3 \\
Qwen3-VL-8B & 1.3 & 1.3 & +0.0 [+0.0, +0.0] & 1.3 \\
InternVL3.5-4B & 0.0 & 0.3 & +0.3 [+0.0, +1.0] & 0.7 \\
InternVL3.5-8B & 0.7 & 0.7 & +0.0 [-1.0, +1.0] & 1.0 \\
Gemini 3.8 Flash$^{\dagger}$ & 31.0 & 29.3 & -1.7 [-6.7, +3.3] & 22.7 \\
GPT-5.6 Terra & 11.0 & 5.3 & -5.7 [-10.0, -1.7] & 12.0 \\
Qwen3.8-Flash & 2.0 & 3.0 & +1.0 [-1.3, +3.3] & 4.0 \\

\bottomrule
\end{tabular}
\caption{\textbf{Teacher Hit@5 under paired state access} (Figure~\ref{fig:s-decisions}a). Percentages and
paired percentage-point differences use 300 source games. SGF adds history,
so it is not an information-matched vision ablation. Missing/invalid answers
score zero. Terra's paired interval uses its complete 300-game matrix; response and
schema coverage are detailed in Appendix~\ref{app:terra-coverage}.}
\label{tab:s-modality}
\end{table}

\subsection{Shorter outputs do not rescue decisions}
\label{sec:output-controls}
Asking for less does not reliably help. For the base model, keeping the
example gives 4/300 hits under either contract (Figure~\ref{fig:s-decisions}b),
and only dropping the example lifts it to 14/300, a paired gain of 3.33
points. For the mixed model the same three arms give 41, 38 and 26 hits,
so the single-field prompt fixes its five invalid answers but lowers Hit@5
by 1.00 points. Among parseable full-T4 answers, ignoring errors in the
other fields adds no teacher hits in any of the nine model and input cells
(Appendix~\ref{app:static-format}).

\begin{table}[t]
\centering\small
\begin{tabular}{lrrrr}
\toprule
Model & Valid/300 & WR MAE & Constant MAE & Exactly 0.5 \\
\midrule
Qwen3-VL-4B & 300 & 35.83 & 35.83 & 300 \\
Qwen3-VL-8B & 300 & 35.83 & 35.83 & 300 \\
InternVL3.5-4B & 300 & 34.89 & 35.83 & 0 \\
InternVL3.5-8B & 300 & 35.78 & 35.83 & 0 \\
Gemini 3.8 Flash & 292 & 37.65 & 35.55 & 0 \\
Qwen3.8-Flash & 297 & 36.76 & 35.82 & 113 \\
GPT-5.6 Terra & 297 & 35.74 & 35.74 & 20 \\

\bottomrule
\end{tabular}
\caption{\textbf{The best baseline reduces value error by 0.94 points.} Image-input teacher-value errors in percentage points. The
constant predicts 0.5 and uses exactly the model's schema-valid IDs.
Terra has 300 returned image-T4 answers, of which 297 are valid.}
\label{tab:value-baseline}
\end{table}

\paragraph{Value prediction.} Table~\ref{tab:value-baseline} compares each
baseline with a constant prediction of 0.5 on the same valid positions.
InternVL3.5-4B reduces mean absolute error from 35.83 to 34.89 points
and InternVL3.5-8B from 35.83 to 35.78. Both Qwen3-VL baselines always
predict 0.5. Gemini's error is 37.65 points against 35.55 for the constant.
For the mixed adapter the paired difference is $-1.70$ points, with a
95\% interval of $[-5.15,1.77]$ (Appendix~\ref{app:value-constant}).

\subsection{Reading the board does not mean updating it}
\label{sec:s-tracking}
\begin{figure}[t]
\centering\includegraphics[width=\linewidth]{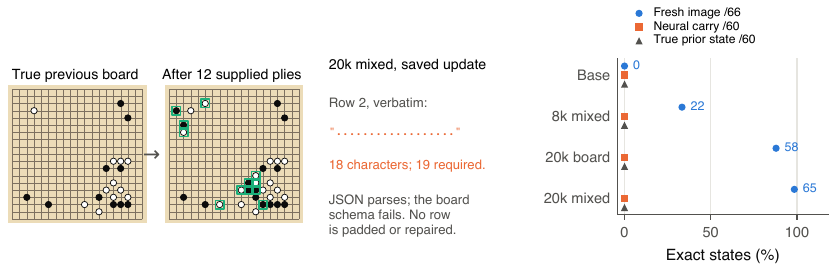}
\caption{\textbf{Exact recognition can coexist with failed state updates.}
The left boards show the first frozen transition (12 supplied plies), with changed intersections boxed. The middle text is the second row of the saved 20k mixed update, verbatim. The right panel plots percentages and labels fresh readings with counts
out of 66. Both update conditions give 0/60 for all four checkpoints shown
(full panel in Table~\ref{tab:adapted-tracking-full}). The syntax control is in
Figure~\ref{fig:s-tracking-control}.}
\label{fig:s-tracking-visual}
\end{figure}

\begin{table}[t]
\centering\small\setlength{\tabcolsep}{4pt}
\begin{tabular}{lrrrrrr}
\toprule
 & Fresh & Neural & Oracle & Oracle & Rule & Rule \\
Model & EM /66 & EM /60 & EM /60 & changed /233 & EM /60 & changed /233 \\
\midrule
Base & 0 & 0 & 0 & 0 & 0 & 0 \\
8k B1-E & 0 & 0 & 0 & 0 & 0 & 0 \\
8k B1-U & 0 & 0 & 0 & 0 & 0 & 0 \\
8k B1-T & 0 & 0 & 0 & 0 & 0 & 0 \\
8k B2 & 4 & 0 & 0 & 2 & 10 & 81 \\
8k B3 & 22 & 0 & 0 & 0 & 20 & 152 \\
20k B1-E & 0 & 0 & 0 & 0 & 0 & 0 \\
20k B1-U & 0 & 0 & 0 & 0 & 0 & 0 \\
20k B1-T & 0 & 0 & 0 & 0 & 0 & 0 \\
20k B2 & 58 & 0 & 0 & 1 & 60 & 233 \\
20k B3 & 65 & 0 & 0 & 1 & 60 & 233 \\

\bottomrule
\end{tabular}
\caption{\textbf{Reading improves with data, updating does not.} Tracking results for the base model and all 8k/20k adapters. Oracle resets the previous state
at every update. Neural and rule carry start from the same first-image
prediction; rule carry then applies supplied moves without reference repair.}
\label{tab:adapted-tracking-full}
\end{table}

The mixed model reconstructs
65/66 fresh tracking images exactly, yet none of its 60 neural-carry updates
is exact. Resetting to the true previous board at every step still gives
0/60, so accumulated error does not explain the failure.

The same split holds across all eleven models
(Table~\ref{tab:adapted-tracking-full}). Fresh reading grows with board
supervision, from 22/66 at 8k to 65/66 at 20k for the mixed arm and from 4/66
to 58/66 for board-only training, and engine-only adapters read no tracking
image exactly. Neural-carry and true-state updates are 0/60 for every model.
Rule carry tracks reading quality instead, reaching 20/60 exact states and
152/233 changed points for the 8k mixed arm and 10/60 and 81/233 for 8k
board-only.

\begin{figure}[t]
\centering
\begin{minipage}[c]{0.44\linewidth}
\centering\includegraphics[width=\linewidth]{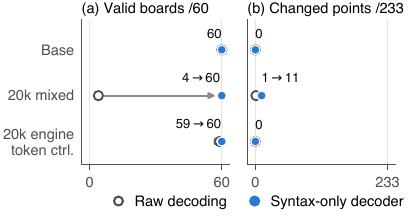}
\end{minipage}\hfill
\begin{minipage}[c]{0.53\linewidth}
\caption{\textbf{Valid serialization does not recover exact updates.}
All 60 transitions start from the true previous board. Exact updates are
0/60 for every model under both decoders, and invalid raw answers receive
zero credit. Changed points are the 233 intersections whose occupancy
changes across the six trajectories (Appendix~\ref{app:board-format}).}
\label{fig:s-tracking-control}
\end{minipage}
\end{figure}

Format errors alone cannot explain these failures. All 60 raw answers
parse, yet only two carried and four reset answers satisfy the board schema.
With the syntax-only decoder every answer becomes a valid board
(Figure~\ref{fig:s-tracking-control}), and correct changed points rise from
1/233 to 11/233, but exact updates stay at zero.

Cell accuracy hides a model that does nothing. The base model copies all 60
previous boards under both decoders, which gives \textbf{98.92\% cell
accuracy and 0/233 correct changed points}, exactly the score
$1-233/(60\times361)$ of a stale board. Only exact-match and changed-point
metrics expose it.

A rule engine fixes the update. When the moves are replayed by rules from
the 20k board-only and mixed models' own first readings, all 60 states and
233 changed points are exact (Appendix~\ref{sec:tracking-results}). This control isolates the benefit of executing the supplied moves by rule.
Only three changed points are captures.

\subsection{Legal decoding extends play to the time limit}
\label{sec:s-action}
\begin{figure}[!t]
\centering
\includegraphics[width=\linewidth]{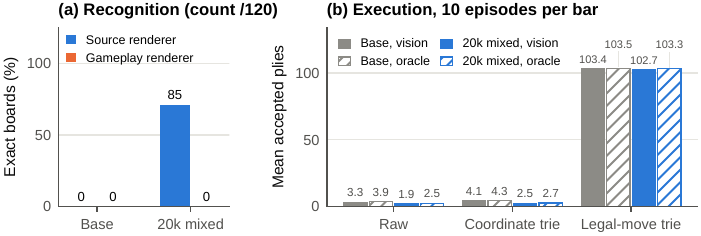}
\caption{\textbf{Assistance lengthens play without completing games.} (a)~Exact boards under two renderers,
plotted as percentages and labeled with counts out of 120 (Table~\ref{tab:repair-interface}).
(b)~Mean accepted plies under raw decoding, a coordinate trie and a
legal-move trie (Table~\ref{tab:repair-play}). Legal masking removes
illegal proposals and runs to the time cap, but all 120 episodes remain
incomplete, so the longer games are not evidence of stronger play.}
\label{fig:app-repair}
\end{figure}

Against the common opponent, 92 of 120 episodes end on an invalid
action, 26 on invalid initialization, one on an inconsistent ledger and one
on wall time. All 40 direct base--mixed matches also remain incomplete.
We count these outcomes separately from losses.

A separate experiment compares three decoders over 120 episodes
(Table~\ref{tab:repair-play}). All 40 raw episodes end on an invalid move.
A coordinate trie prevents malformed answers, but illegal moves still end
all 40 episodes after 2.5 to 4.3 plies on average across conditions.
Replacing the image with the oracle state changes each mean by less than one ply.

A legal-move trie rules out illegal proposals. The four groups average
102.7 to 103.5 accepted plies, but all 40 episodes reach the 1,200-second
limit without the model passing
(Figure~\ref{fig:app-repair}b, Appendix~\ref{sec:repair}). Gameplay uses its
own prompts and renderer, so these outcomes are not comparable with static
scores (Appendix~\ref{sec:closedloop-transfer}).

\section{Replication, Direct Updates, and Policy Controls}
\label{sec:rebuttal-main}
We test three seeds, 1,000 new games, palette shifts, direct update training
and a strong downstream policy (Appendix~\ref{app:rebuttal}).

\begin{figure}[t]
\centering
\includegraphics[width=0.92\linewidth]{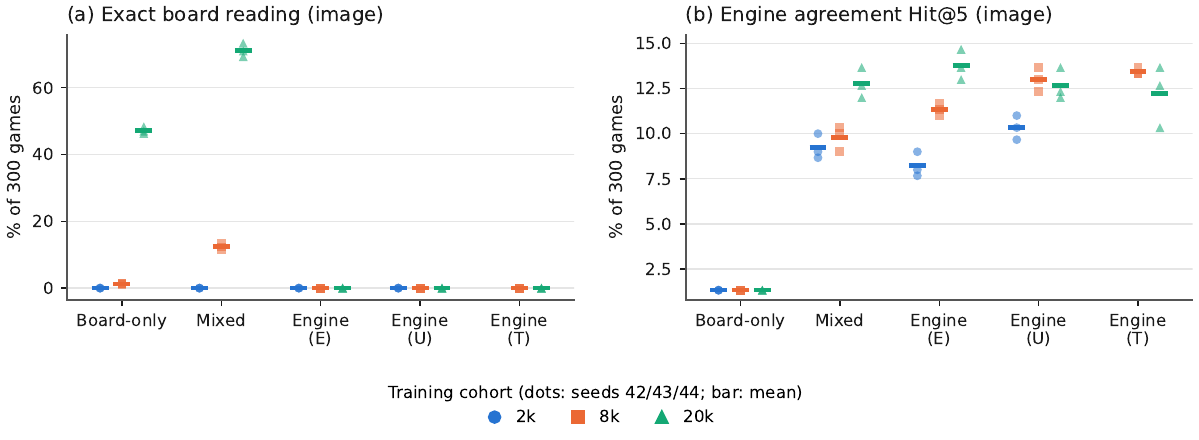}
\caption{\textbf{Three seeds.} Dots show seeds 42, 43 and 44. Bars show
means. At 20k, mixed training improves board reading in every seed but
shows no consistent Hit@5 advantage over the token control.}
\label{fig:rebuttal-seeds-main}
\end{figure}

\paragraph{Seeds and new games.} The mixed model reads 69.3/71.0/73.3\% of
boards exactly over three seeds, yet its image Hit@5 minus the token control
is $+0.00$, $-0.67$ and $+2.33$ points, each 95\% interval containing zero
(Figure~\ref{fig:rebuttal-seeds-main}). On 1,000 positions from new games it
reads $72.2\pm0.9$\% of boards with $10.0\pm0.3$\% Hit@5, against
$12.4\pm0.3$\% for the token control (three seeds). Its board reading falls
to 0/120 under a line-art palette in every seed. Across these same positions,
the mixed model records 10--12 teacher hits in the original palette and
10--11 in line art.

\begin{figure}[t]
\centering
\includegraphics[width=0.72\linewidth]{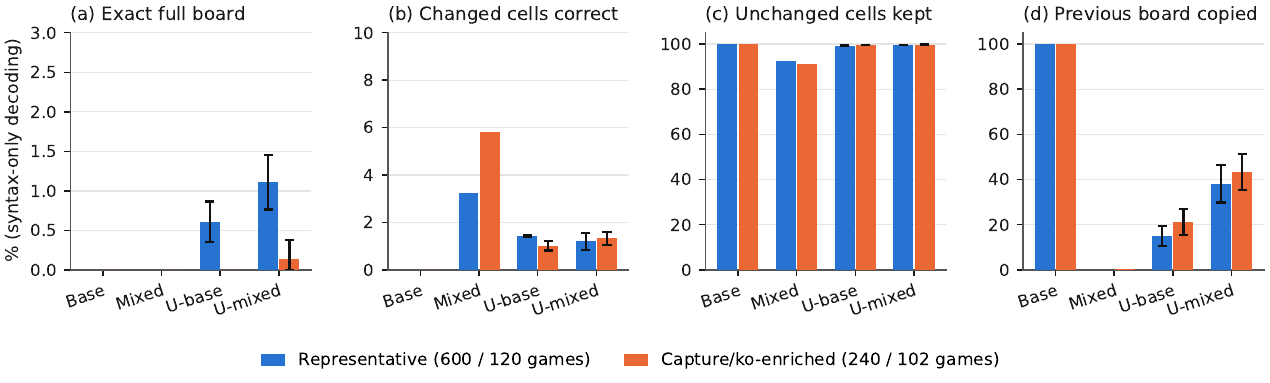}
\caption{\textbf{Exact updates remain rare after direct training.} Base and
Mixed are frozen; U-base and U-mixed are trained on transitions (3 seeds;
bars: mean $\pm$ SD, clipped to $[0,100]$).}
\label{fig:rebuttal-update-main}
\end{figure}

\paragraph{Direct update training.} Six adapters trained on 8,000 transitions
update only about 1\% of 600 held-out windows exactly and 0--0.14\% of 240
capture/ko windows. On the 600 windows they preserve over 99\% of unchanged cells but get
fewer than 2\% of changed cells right on average. Exact updates are also rare
on held-out windows from the training distribution (Figure~\ref{fig:rebuttal-update-main}).

\paragraph{A strong policy on the model's reading.} Given to KataGo at 4,096
visits, the mixed model's board readings yield an acceptable move on 82.7\%
of games, the board-only model's on 71.0\% and the true board on 100\%. Better
readings thus help a fixed strong policy choose moves.
A Gemini closed-loop subset (24 episodes, text-list assistance) also finished
no game.

\section{Conclusion}
Go-MLLM-Bench queries the same Go states via images, exact matrices and move
histories, scoring board reading, decisions and updates separately. With
training games held apart from evaluation and with matched controls,
mixed training improves board reading but gives no consistent Hit@5 gain
over the token control on 300 games. It trails the control in all three
seeds on 1,000 new games. A rule engine using the model's initial readings
recovers all 60 tracking states that the model fails to update exactly.
Even with direct update training, exact matches stay near 1\% on 600
held-out windows (Section~\ref{sec:rebuttal-main}). Legal decoding extends
play, but all 40 episodes reach the time limit.

\clearpage
\section*{AI Use Statement}
AI assistants helped search for sources, and revise text and code. The authors are
responsible for the claims, citations, interpretations and final manuscript.

\section*{Reproducibility Statement}
Evaluation harnesses, prompt templates, training and figure-reproduction
scripts, split manifests, and the 24-episode Gemini closed-loop transcript
archive are publicly released at
\url{https://github.com/jiaqingxie/go-mllm-bench}. All benchmark cohorts
(the primary 300-game benchmark, the 1,000-game and palette-transfer panels,
tracking and capture/ko update splits, rule-history tests, visual stress
probes, and closed-loop starts) and all nested training cohorts (2k/8k/20k
static supervision with the 120-game validation split, plus the 8,000-window
direct-update training and 800-window validation splits) are publicly released
at \url{https://huggingface.co/datasets/jiaxie/go-mllm-bench}.

\section*{Ethics Statement}
Human game records originate from JGDB, whose publisher releases them into
the public domain~\citep{jgdb}. The study evaluates game states and moves,
not player attributes; unnecessary player metadata are excluded.
Board references are checked by SGF replay and image audits; policy and value
labels are finite-search KataGo outputs. These automated checks are not
represented as independent human image review.

\bibliographystyle{iclr2027_conference}
\bibliography{references}
\clearpage
\appendix
\section{Data and Evaluation Protocol}
\label{app:data-details}
\label{sec:task-catalog}

\subsection{Human-game source and sampling}
The human-game corpora originate from Joe's Go Database (JGDB), which its
publisher releases into the public domain~\citep{jgdb}.
SGF records are replayed and eligible 19$\times$19 positions are sampled with
fixed random seeds, subject to move-range and validity filters. Source splits
are grouped by game. Human next moves are recorded actions; policy and value
references are generated by KataGo, rather than human annotations of optimal
play. The retained source exports contain 100,000 static positions from
100,000 games and 34,675 trajectory positions from 698 games.

The reported benchmark is the frozen 300-position subset of these source
exports. Its teacher budget is 64 visits, with Tromp--Taylor rules and komi
7.5. Earlier upstream real/self-play generation used different sampling and
analysis settings; those collections do not replace the membership or labels
behind the results in this paper. Some one-off local preprocessing scripts
were not retained. The available manifests, fixed examples, scoring code and
reported configuration define the reproducibility scope.

The final set has one position per source game, with fixed quotas of 100
opening, 100 middle and 100 late positions and 150 per side to play.
Selection within quotas uses seeded hash order and validity, not model
performance. Original image bytes are preserved: each 768$\times$768 image
contains coordinates and a last-move marker. SGF replay and image checks
cover all 108,300 intersections. Independent human image review has not been
completed.

\begin{table}[!htbp]
\centering\small
\begin{tabular}{lr}
\toprule
Property & Frozen benchmark \\
\midrule
Positions / source games & 300 / 300 \\
Move-number range & 20--270 \\
Stone count: range / median & 20--254 / 117.5 \\
Teacher-list length 1 / 2 / 3 / 4 / 5 & 21 / 26 / 30 / 41 / 182 \\
Human move equals teacher best & 136/300 \\
Human / teacher-best PASS targets & 0 / 0 \\
History-repetition-forbidden positions & 0 \\
\bottomrule
\end{tabular}
\caption{Coverage of the evaluated cohort. Phase boundaries are moves
20--80, 81--180 and 181--280. The absence of PASS targets and repetition
cases limits claims about those rule situations.}
\label{tab:dataset-statistics}
\end{table}

\begin{figure}[!htbp]
\centering
\includegraphics[width=\linewidth]{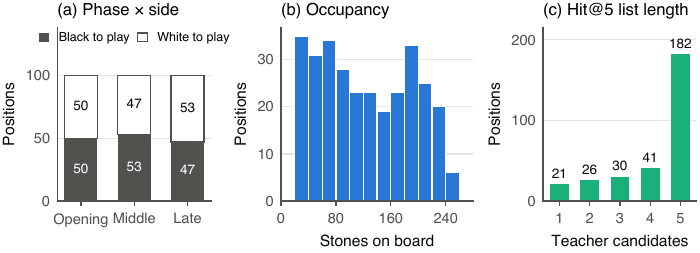}
\caption{Coverage of the 300 benchmark positions (Table~\ref{tab:dataset-statistics}).
(a)~Phase quotas are exact; side to play is balanced overall (150/150), not
within each phase. (b)~Stone counts in 20-stone bins. (c)~Teacher lists hold
one to five candidates, so Hit@5 uses the available list. These are dataset
counts, not model outcomes.}
\label{fig:app-dataset}
\end{figure}

All 300 source games and D4-equivalent board-plus-side states are excluded
from the original 131,307 training rows and the intervention exports.
The 120-game training-validation panel, 12-game native diagnostics and
six-game tracking cohort have their own recorded exclusions. The original
200 and added 100 form one primary set. The latter cannot also serve as an
unopened confirmation set. No benchmark checkpoint selection is performed,
but same-source construction and development exposure preclude a certified
blind-test claim; pretraining overlap is unknown.

\subsection{Output contracts and inference}
Image and matrix policy inputs share side, rules, komi, last move and
history-dependent repetition prohibitions. SGF inputs end at the queried
position and exclude the future human move, but supply extra history.
Coordinates use A--T without I and rows 1--19 from bottom to top; matrices
list row 19 first. The marker task withholds its target coordinate.

\begin{table}[!htbp]
\centering\small
\begin{tabularx}{\linewidth}{lX}
\toprule
Task & Required JSON fields and constraints \\
\midrule
T1 & \texttt{board}: exactly 19 strings of 19 characters from
\texttt{B}, \texttt{W}, \texttt{.}. \\
T2 & \texttt{last\_move}: one coordinate or PASS. \\
T3 & \texttt{human\_next\_move}: one coordinate or PASS. \\
T4 & \texttt{best\_move}, \texttt{top\_moves}, \texttt{black\_winrate},
\texttt{black\_score\_lead}. The list has 1--5 distinct moves, best first;
its first move equals \texttt{best\_move}. Probability is finite in $[0,1]$;
score lead is finite, with positive values favoring Black. \\
\bottomrule
\end{tabularx}
\caption{Strict schemas. Additional keys, prose, fences, duplicate keys,
invalid dimensions and nonfinite or overflowing numbers fail validation.
Coordinate case and surrounding whitespace are normalized; boards are not
repaired. T4 endpoints require all four fields to be valid.}
\label{tab:output-contracts}
\end{table}

Local inference uses native processors, BF16/SDPA and greedy direct-answer
decoding, with limits of 1,024 tokens for boards, 256 for moves and 512 for
engine JSON. We neither request nor evaluate chain-of-thought. Model-specific
visual preprocessing and undisclosed provider computation are not matched.

\begin{table}[!htbp]
\centering\small\setlength{\tabcolsep}{4pt}
\begin{tabular}{lll}
\toprule
Checkpoint & Revision prefix & Visual-input bounds \\
\midrule
Qwen3-VL-4B-Instruct & \texttt{ebb281ec70b0} & 200,704--802,816 pixels \\
Qwen3-VL-8B-Instruct & \texttt{0c351dd01ed8} & 200,704--802,816 pixels \\
InternVL3\_5-4B-HF & \texttt{6bd448740211} & 1--12 patches \\
InternVL3\_5-8B-HF & \texttt{741a7d030204} & 1--12 patches \\
\bottomrule
\end{tabular}
\caption{Pinned local checkpoints. Manifests retain complete revisions,
weight hashes, prompts and processor settings. Gateway names are requested
service aliases, not independently certified upstream identities.}
\end{table}

\paragraph{Metrics and uncertainty.}
Teacher Hit@5 checks the predicted \emph{single best move} against the
teacher's available list; short lists are not padded. Human accuracy uses
the observed human action. Legality replays full history, including
positional superko and the specified self-capture rule. Binary endpoints
retain missing and schema-invalid outputs as failures. Conditional numerical
errors show coverage and compare models with constants on identical valid
IDs. Black-relative values do not change convention with side to play.
These scores measure teacher agreement, not optimal-move regret, outcome
calibration or Elo.

The primary modality contrast uses 10,000 paired game-bootstrap resamples
with seed 20260906; the transfer analyses use seed 20260914. Binary-rate
Wilson intervals and paired intervals are descriptive, without multiplicity
adjustment or training-seed uncertainty. No returned answer is retried
because it is wrong. Compatible earlier answers are reused only when IDs
and model-visible inputs agree.

\paragraph{Value prediction needs a matched constant.}
\label{app:value-constant}
Both local Qwen baselines output Black probability 0.5 on all 300 image
T4 queries, matching a constant predictor's 35.83-point MAE. Gemini's
variable outputs have 37.65-point MAE on 292 valid answers, versus 35.55
for constant 0.5 on those same IDs (Table~\ref{tab:value-baseline}).
More variable predictions and stronger move agreement therefore do not
establish more accurate numerical assessment.

The 20k mixed model has MAE 34.09 versus 35.79 for the matched constant
on its 295 valid answers. Their paired difference is $-1.70$ points,
$[-5.15,1.77]$, which does not establish a value advantage despite value
supervision in every engine-trained arm. Valid coverage and the same-ID
constant are necessary to interpret conditional errors; these remain
errors relative to the fixed teacher, not game-outcome calibration.

\subsection{Coverage and completed Terra acquisition}
\label{app:terra-coverage}
Six baseline matrices contain all 2,400 responses. Gemini has 2,399;
its missing image-engine response scores zero for accuracy. Terra's final
23 transport-missing requests are completed using the same requested model
alias, frozen inputs, prompts and requested token budgets. Every earlier successful
response is retained, including malformed and incorrect answers; no answer
is resampled on the basis of quality. Two preceding model-access failures
produce no answers and are retained in the request audit. All 23 newly
completed requests return the requested alias. The continuation uses Chat
and Responses transports, including streamed recovery after logged failures
or cancellation during the route switch. Task text, image bytes, requested
reasoning effort and output-token limits are unchanged; every successful
benchmark answer from the transport checks is retained. The gateway nevertheless reports reasoning
and output-token use beyond requested limits on retained responses, so
these settings do not establish equal inference compute. Gateway labels do not
independently certify upstream checkpoint identity or stability over time.
Table~\ref{tab:terra-coverage} distinguishes acquisition from schema validity
and task correctness; all binary endpoints use 300 as their denominator.

\begin{table}[!htbp]
\centering\small
\begin{tabular}{llrrr}
\toprule
Endpoint & Input & Returned & Schema-valid & Correct \\
\midrule
Board EM & image & 300/300 & 115/300 & 17/300 \\
Marker & image & 300/300 & 299/300 & 261/300 \\
Human & image & 300/300 & 300/300 & 25/300 \\
Human & matrix & 300/300 & 299/300 & 21/300 \\
Human & sgf & 300/300 & 294/300 & 18/300 \\
Teacher Hit@5 & image & 300/300 & 297/300 & 33/300 \\
Teacher Hit@5 & matrix & 300/300 & 295/300 & 16/300 \\
Teacher Hit@5 & sgf & 300/300 & 281/300 & 36/300 \\

\bottomrule
\end{tabular}
\caption{Completed Terra gateway results, with 300 positions per row.
The policy endpoint is membership of the predicted single best move in
the teacher's available top-five list. Invalid responses receive no credit.}
\label{tab:terra-coverage}
\end{table}

\FloatBarrier
\section{Controlled Training and Complete Adapter Results}
\label{sec:study-design}
\label{sec:adapted300}

\subsection{Supervision and optimization}
The initial 14 adapters use Qwen3-VL-4B-Instruct, nested 2k/8k/20k cohorts,
one epoch, seed 42 and a fixed final-epoch checkpoint. The same 120 disjoint
validation games are used throughout. LoRA~\citep{hu2022lora} targets language
attention Q/K/V/O projections with rank 32, alpha 64 and dropout 0.05;
the vision encoder and merger remain frozen. Training uses BF16/SDPA,
batch size 2, eight accumulation steps, learning rate $2\times10^{-5}$,
cosine decay, 0.03 warmup and 0.01 weight decay. Image bounds are
200,704--802,816 pixels. Assistant targets and their ending are supervised;
prompt, image and padding tokens are masked. Native-processor checks verify
the masks and zero truncation within the 4,096-token limit. Each final
adapter is independently reloaded before evaluation.

\begin{table}[!htbp]
\centering\small
\begin{tabularx}{\linewidth}{lXX}
\toprule
Arm & Targets & Matched quantity / limitation \\
\midrule
B1-E & Full engine JSON (T4) & Same distinct engine examples as B3. \\
B1-U & Repeated T4 & Same optimizer updates as B3; fewer target tokens. \\
B1-T & Repeated T4 prefix & Approximately B3 target tokens; more updates. \\
B2 & Board JSON (T1) & State supervision only. \\
B3 & T1 and full T4 & Joint board, policy and value supervision. \\
\bottomrule
\end{tabularx}
\caption{Four arms at 2k and five at 8k/20k, totaling 14 adapters.
B1-T is absent at 2k. No arm uses rationale targets. These controls match
different quantities and do not jointly match exposure, updates and FLOPs.}
\label{tab:training-target-contract}
\end{table}

\begin{table}[!htbp]
\centering\small\setlength{\tabcolsep}{5pt}
\begin{tabular}{llrrr}
\toprule
Cohort & Arm & Example exposures & Steps & Target tokens \\
\midrule
2k & B1-E & 2,000 & 125 & 93,640 \\
 & B1-U & 4,000 & 250 & 187,280 \\
 & B2 & 2,000 & 125 & 293,540 \\
 & B3 & 4,000 & 250 & 387,180 \\
\midrule
8k & B1-E & 8,000 & 500 & 374,938 \\
 & B1-U & 16,000 & 1,000 & 749,876 \\
 & B1-T & 33,002 & 2,063 & 1,546,737 \\
 & B2 & 8,000 & 500 & 1,171,819 \\
 & B3 & 16,000 & 1,000 & 1,546,757 \\
\midrule
20k & B1-E & 20,000 & 1,250 & 937,103 \\
 & B1-U & 40,000 & 2,500 & 1,874,206 \\
 & B1-T & 82,464 & 5,154 & 3,863,884 \\
 & B2 & 20,000 & 1,250 & 2,926,778 \\
 & B3 & 40,000 & 2,500 & 3,863,881 \\
\bottomrule
\end{tabular}
\caption{Recorded training budgets. Exposures include repeated examples.
The 20k B3/B1-T difference is three target tokens but 2,654 optimizer steps.
Increasing unique training games also increases work under this recipe.}
\label{tab:training-budgets}
\end{table}

\subsection{All final checkpoints on the same 300 games}
Every adapter returns all 2,400 answers; the base responses are reused.
Table~\ref{tab:adapted300} reports all image endpoints. The 20k B3 and B1-T
teacher-hit difference is 0.0 percentage points with paired 95\% interval
$[-4.67,4.67]$. Their equal 41/300 counts do not prove policy equivalence.
On the 208 games where B3 gains exact state, it gains 21 teacher hits and
loses 21. On the remaining 92 games it gains four and loses four.
These post-training strata are descriptive, not causal mediation estimates.

\begin{table}[!htbp]
\centering\small\setlength{\tabcolsep}{3.2pt}
\begin{tabular}{lrrrrrrrr}
\toprule
Checkpoint & Board EM & Cell & Marker & Human & Hit@5 & Legal & WR MAE & Valid \\
\midrule
Base & 0.0 & 5.0 & 3.3 & 0.0 & 1.3 & 27.7 & 35.83 & 300/300 \\
2k B1-E & 0.0 & 4.8 & 13.0 & 3.7 & 9.0 & 57.0 & 35.61 & 300/300 \\
2k B1-U & 0.0 & 2.7 & 10.3 & 3.7 & 10.3 & 57.3 & 35.75 & 300/300 \\
2k B2 & 0.0 & 6.2 & 2.0 & 0.0 & 1.3 & 27.7 & 35.83 & 300/300 \\
2k B3 & 0.0 & 7.6 & 8.0 & 3.7 & 10.0 & 54.7 & 35.48 & 298/300 \\
8k B1-E & 0.0 & 1.1 & 12.0 & 5.7 & 11.0 & 53.3 & 33.96 & 300/300 \\
8k B1-U & 0.0 & 1.3 & 12.3 & 6.0 & 13.0 & 57.0 & 37.79 & 299/300 \\
8k B2 & 1.3 & 56.1 & 0.3 & 0.0 & 1.3 & 27.7 & 35.83 & 300/300 \\
8k B3 & 13.3 & 78.0 & 0.3 & 4.3 & 9.0 & 57.7 & 34.12 & 300/300 \\
8k B1-T & 0.0 & 0.2 & 11.0 & 7.0 & 13.3 & 52.3 & 33.99 & 300/300 \\
20k B1-E & 0.0 & 0.1 & 12.7 & 7.0 & 13.0 & 55.0 & 34.14 & 300/300 \\
20k B1-U & 0.0 & 0.0 & 10.3 & 5.7 & 12.3 & 53.3 & 33.15 & 299/300 \\
20k B2 & 47.0 & 94.0 & 0.3 & 0.0 & 1.3 & 27.7 & 35.83 & 300/300 \\
20k B3 & 69.3 & 97.4 & 0.0 & 4.3 & 13.7 & 58.7 & 34.09 & 295/300 \\
20k B1-T & 0.0 & 0.0 & 17.0 & 5.7 & 13.7 & 60.3 & 33.32 & 300/300 \\

\bottomrule
\end{tabular}
\caption{Complete image-input results on 300 games, seed 42. Accuracy,
cell accuracy and legality are percentages, with invalid answers scoring
zero. WR MAE is conditional Black-probability error in percentage points;
Valid is its schema-valid count. Results are not selected by test score.}
\label{tab:adapted300}
\end{table}

The 20k mixed model's value error is 34.09 versus 35.79 for constant 0.5
on its 295 valid answers; the paired difference is $-1.70$ points,
$[-5.15,1.77]$. Every engine-supervised arm trains probability and score
lead, but this interval does not establish a value advantage. All intervals
measure game variation, not training-seed variation.

\subsection{Explicit state replacement for a fixed policy}
\label{sec:state-policy-intervention}
We hold the 20k B1-T decision policy fixed and supply true occupancy or the
20k B2/B3 board predicted from the same image. Side, rules, komi, last move,
system instruction and budget remain fixed. Among 600 predicted-state
conditions, 349 exact prompt matches reuse saved answers, 228 require new
inference and 23 fail upstream formatting. Invalid states receive no policy
call and count as end-to-end failures.

\begin{table}[!htbp]
\centering\small
\begin{tabular}{lrrrr}
\toprule
State for fixed B1-T & Exact input & Available & Hit@5 & Legal \\
\midrule
True matrix & 300 & 300 & 13 & 230 \\
20k B2 prediction & 141 & 284 & 12 & 215 \\
20k B3 prediction & 208 & 293 & 12 & 225 \\
\bottomrule
\end{tabular}
\caption{Counts over the same 300 positions. No upstream board is repaired.}
\label{tab:state-policy-intervention}
\end{table}

B3 improves the legal-action count over B2 but not teacher hits; their
paired Hit@5 difference has interval $[-1.0,1.0]$ points. The fixed policy
itself is weak on true matrices (13/300 versus 41/300 with images).
This limits sensitivity to state improvements. The follow-up tests an
explicit interface after observing earlier results; it is neither independent
confirmation nor an intervention on an internal model representation.

\subsection{Prompt and processor diagnostics}
\label{app:followup}
Twelve additional development games exclude the benchmark and training
game/D4 states. Each 208-query native diagnostic comprises 96 original-prompt,
84 example-free, 24 image-shuffled and four split-processor queries.
Qwen3-VL-4B and InternVL3.5-4B produce identical tensors and answers across
the split-processor checks. This compares two routes within one implementation,
not independent inference engines. Removing examples changes 83/84 and 76/84
parsed answers, respectively, but produces no image teacher hits in either
12-game base-model panel.

\begin{table}[!htbp]
\centering\small
\begin{tabular}{lrrrrr}
\toprule
Model & Board exact & Teacher hit & No-example hit & Shuffle changed & Gain/loss \\
\midrule
Base & 0/12 & 0/12 & 0/12 & 0/12 & 0/0 \\
20k B1-E & 0/12 & 1/12 & 0/12 & 12/12 & 0/1 \\
20k B1-U & 0/12 & 1/12 & 1/12 & 12/12 & 0/0 \\
20k B1-T & 0/12 & 1/12 & 1/12 & 12/12 & 0/0 \\
20k B2 & 5/12 & 0/12 & 0/12 & 0/12 & 0/0 \\
20k B3 & 9/12 & 1/12 & 1/12 & 11/12 & 1/1 \\

\bottomrule
\end{tabular}
\caption{Base and all five 20k adapters on the same 12-game diagnostics.
Gain/loss compares no-example and original teacher hits. Shuffle changed
counts answer changes, not correct decisions on a legitimate input.}
\label{tab:mechanism-diagnostic}
\end{table}

For B3, removing examples preserves 1/12 teacher hits through one gain and
one regression. Its responses change on 11/12 shuffled image-policy inputs.
Input sensitivity alone therefore does not show correct use of the state.

\subsection{Static output contract controls}
\label{app:static-format}
A frozen follow-up evaluates the base, 20k B3 and 20k B1-T checkpoints on
the same 300 games, using images, true matrices and SGF prefixes. Each
input is queried under three contracts: the original four-field T4 JSON,
a sole \texttt{best\_move} field retaining the D4 example, and a sole
\texttt{best\_move} field without an example. Only the final task instruction
changes; all arms use greedy decoding and the same 512-token limit, with no
decoding constraint. All 8,100 static responses are generated afresh.
Strict Hit@5 requires the corresponding full contract. A separate diagnostic
extracts \texttt{best\_move} from parseable original-contract responses even
when their other fields fail validation; it does not replace strict scoring.

\begin{table}[!htbp]
\centering\small\setlength{\tabcolsep}{4pt}
\begin{tabular}{llrrrr}
\toprule
 & & Full T4 & Move + example & Move only & Full best field \\
Model & Input & (Valid, Hit@5) & (Valid, Hit@5) & (Valid, Hit@5) & Hit@5 \\
\midrule
Base & Image & (300, 4) & (300, 4) & (293, 14) & 4 \\
Base & Matrix & (300, 4) & (300, 4) & (300, 10) & 4 \\
Base & SGF & (300, 4) & (300, 4) & (96, 0) & 4 \\
20k mixed & Image & (295, 41) & (300, 38) & (300, 26) & 41 \\
20k mixed & Matrix & (298, 30) & (300, 7) & (300, 26) & 30 \\
20k mixed & SGF & (299, 23) & (300, 6) & (300, 19) & 23 \\
20k engine token & Image & (300, 41) & (300, 34) & (300, 35) & 41 \\
20k engine token & Matrix & (300, 15) & (300, 8) & (300, 18) & 15 \\
20k engine token & SGF & (291, 2) & (285, 2) & (11, 0) & 2 \\

\bottomrule
\end{tabular}
\caption{Output contract controls; all counts use 300 games. ``Move only''
removes the example; the other single-field arm retains D4. The last column
is a permissive diagnostic on the original T4 responses.}
\label{tab:static-format}
\end{table}

The full-T4 controls match all 900 historical response strings for each
of the base and mixed models. For B1-T, only 89/900 complete responses match;
the best-move fields agree on 278/300 image, 243/300 matrix and 280/300 SGF
queries. Prompt and adapter fingerprints match, but this run uses H100 while
the original uses H200. We do not identify the cause of every difference.
All output-contract contrasts use the fresh controls on the same device;
the original tables are retained as their own frozen experiment.

These are protocol sensitivity tests on development-exposed games, not
independent confirmation. Output contract and example removal are distinct
interventions, and neither isolates an internal reasoning mechanism. Paired
intervals resample the 300 source games 10,000 times with seed 20260926;
they do not capture training-seed uncertainty or adjust for multiplicity.

\FloatBarrier
\section{State Tracking and Closed-Loop Evaluation}
\label{sec:tracking-results}
\label{app:transfer-details}

\subsection{Tracking protocol and the complete model panel}
Six disjoint games provide 11 observations each and every intervening SGF
move. Each model makes 66 fresh-image predictions and 60 updates in each
of four conditions: neural carry from its first image prediction, or true
state resets every one, five or ten transitions. All 306 responses are
available for B0 and the ten 8k/20k adapters (3,366 in total).
Gaps span 1--17 supplied plies. Changed-cell accuracy uses the difference
between consecutive true states, without repairing the model's prediction.
Every invalid state scores zero. Only three of the 233 changed intersections
are captured stones, so capture coverage is limited.

The rule control executes placements, captures and passes in the predicted
initial occupancy. Invalid initial schemas, nonviable groups or placements
conflicting with the ledger cause permanent failure for that trajectory;
later observations remain in the denominator. B2/B3 at 20k initialize all
six trajectories correctly and therefore reach 60/60 exact states and
233/233 changed points. Oracle-initialized rule replay yields the same
counts as an implementation check, not a learned-model result.

For 20k B3, all 60 neural-carry and all 60 oracle-step outputs parse as JSON,
but only 2 and 4 satisfy the board schema. Both conditions have zero exact
states; oracle-step changed-cell correctness is 1/233. By contrast, B0 copies
the previous board on all 60 oracle-step updates, yielding
$1-233/(60\times361)=98.92\%$ cell accuracy with no correct changed points.
These are different observable failures, not evidence that the same internal
mechanism fails in both models.

\subsection{Separating board serialization from content}
\label{app:board-format}
The same three checkpoints used in Appendix~\ref{app:static-format} each
receive the true previous board and supplied moves for all 60 transitions.
A fresh raw arm is paired with a syntax-constrained arm using identical
prompts, input tensors, greedy decoding, EOS and a 1,024-token limit.
The constraint permits any canonical sole-key JSON containing 19 strings
of 19 B/W/. characters, including impossible occupancies. It has no access
to the current reference board, legal actions or teacher labels.

\begin{table}[!htbp]
\centering\small
\begin{tabular}{llrrrr}
\toprule
Model & Decoder & Valid /60 & Exact /60 & Changed /233 & Cell (\%) \\
\midrule
Base & raw & 60 & 0 & 0 & 98.92 \\
Base & syntax & 60 & 0 & 0 & 98.92 \\
20k mixed & raw & 4 & 0 & 1 & 6.37 \\
20k mixed & syntax & 60 & 0 & 11 & 92.64 \\
20k engine token & raw & 59 & 0 & 0 & 97.27 \\
20k engine token & syntax & 60 & 0 & 0 & 98.90 \\

\bottomrule
\end{tabular}
\caption{Matched board syntax control with a true-state reset at every
transition. Invalid boards receive zero cell credit. All 360 first responses
are retained; no answer is retried on the basis of correctness.}
\label{tab:board-format}
\end{table}

The constraint makes all 60 mixed-model outputs schema-valid, versus four
in the raw arm, but exact updates remain 0/60 and changed-point correctness
is 11/233 versus 1/233. The base model copies all 60 previous boards under
both decoders; B1-T copies 59 under each. Thus malformed serialization does
not fully explain the retained update failures. The constraint changes the
decoder and does not identify the cause of the remaining content errors.
Intervals resample the six source games, not 60 independent transitions.
No model is retrained or selected; all three use seed-42 checkpoints where
applicable. Base and mixed runs use H200, and B1-T uses H100, with identical
hardware within each paired comparison; latency is not compared across them.

\subsection{Common opponent and direct matches}
\label{sec:closedloop-transfer}
\label{app:closedloop-protocol}
B0, 20k B3 and 20k B1-T each face 64-visit KataGo on five fixed starts,
both colors and four access modes (120 episodes). Direct B0--B3 matches
use the same starts, colors and symmetric modes (40 matches).
All conditions use Tromp--Taylor rules and komi 7.5.

\begin{description}
\item[Vision.] A fresh image for each decision.
\item[Legality feedback.] The same image and one correction opportunity
after a malformed or illegal proposal; no legal-move list or engine advice.
\item[Rule-maintained state.] A T1 initial-image reconstruction followed
by deterministic occupancy updates. Later decisions receive the ledger matrix.
Invalid initialization or inconsistent updates terminate the episode.
\item[Oracle state.] The true current matrix at every decision, without
an image; this is a privileged-access control.
\end{description}

The prompt includes role, last move and accepted actions since the start.
The adjudicator retains the preceding full SGF history for superko but does
not expose it as extra model context. Models return the T4 object; all fields
must pass schema validation before \texttt{best\_move} is played.
Other candidates never replace an illegal proposal. The dynamic renderer
uses 768-pixel wood boards, 7.5\% margins and a red hollow-square marker,
so static-to-gameplay comparisons change both rendering and prompt context.

\begin{table}[!htbp]
\centering\small
\begin{tabular}{lrrr}
\toprule
Budget & Common opponent & Direct match & Action repair \\
\midrule
Accepted plies & 120 & 120 & 256 \\
Model calls & 64 & 64 per player & 128 \\
Generated tokens & 32,768 & 32,768 per player & 8,192 \\
Tokens per decision & 512 & 512 & 64 \\
Wall time (seconds) & 600 & 600 & 1,200 \\
\bottomrule
\end{tabular}
\caption{Frozen episode limits. Common/direct ledger initialization allows
1,024 tokens within the same episode budget. All model, engine and rendering
time counts toward wall time; late actions are not accepted. Repair uses a
separate move-only prompt and fresh matched controls.}
\label{tab:dynamic-budgets}
\end{table}

Common-opponent policies use H100; both direct-match policies share H200.
Latency is not pooled across these experiments. Only two consecutive passes
complete a scored game. Invalid actions, initialization failures, inconsistent
ledgers and budget exhaustion remain incomplete, not losses. Every accepted
move and termination is independently replayed and checked against saved
responses, prompts and checkpoint identities.

\begin{table}[!htbp]
\centering\small\setlength{\tabcolsep}{3pt}
\begin{tabular}{lrrr rrr rrr}
\toprule
 & \multicolumn{3}{c}{Base} & \multicolumn{3}{c}{20k mixed} & \multicolumn{3}{c}{20k engine-only} \\
Mode & Complete & Plies & Invalid & Complete & Plies & Invalid & Complete & Plies & Invalid \\
\midrule
Vision & 0/10 & 1.7 & 10/16 & 0/10 & 1.5 & 10/15 & 0/10 & 1.1 & 10/13 \\
Legality feedback & 0/10 & 1.7 & 20/26 & 0/10 & 2.5 & 23/33 & 0/10 & 5.5 & 21/46 \\
Rule-maintained state & 0/10 & 0.0 & 0/0 & 0/10 & 1.3 & 3/9 & 0/10 & 0.0 & 0/0 \\
Oracle state & 0/10 & 4.5 & 10/30 & 0/10 & 2.5 & 10/20 & 0/10 & 4.1 & 10/28 \\

\bottomrule
\end{tabular}
\caption{Common-opponent results, ten related episodes per model/mode.
Plies count accepted actions by both players. Invalid counts include
corrections; 0/0 means initialization failed before a proposal.}
\label{tab:closedloop-transfer}
\end{table}

\begin{figure}[!htbp]
\centering
\includegraphics[width=\linewidth]{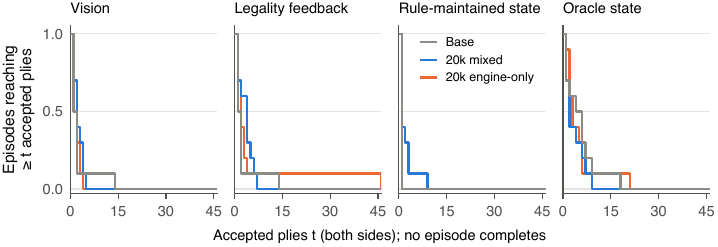}
\caption{Episode survival in the common-opponent evaluation
(Table~\ref{tab:closedloop-transfer}): fraction of the ten episodes per
model and mode that reach at least $t$ accepted plies. Most episodes end
within ten plies in every mode, including oracle state; none completes.}
\label{fig:app-survival}
\end{figure}

There are 0/120 common-opponent completions: 92 episodes end on invalid
final actions, 26 on invalid initialization, one on ledger inconsistency
and one on wall time. All 40 direct matches are also incomplete, providing
no scored wins or win-rate estimate. The five starts are the independent
units, not the repeated modes and color swaps.

\subsection{Separating output syntax from action legality}
\label{sec:repair}
Base and mixed models use a fresh sole-key \texttt{move} JSON prompt on
the same five starts and two colors, with either an image or oracle state.
Three matched arms use raw greedy decoding, a token trie over all 361
coordinates plus PASS, or the same trie restricted to full-history legal
actions. The last arm supplies rule assistance without engine rankings.
Its legality is guaranteed by the tool and is not learned rule competence.

\begin{table}[!htbp]
\centering\small\setlength{\tabcolsep}{4pt}
\begin{tabular}{lllrrrr}
\toprule
Model & State & Constraint & Complete & Mean plies & Invalid/proposed & Wins/scored \\
\midrule
Base & vision & raw & 0/10 & 3.3 & 10/24 & -- \\
Base & vision & syntax & 0/10 & 4.1 & 10/28 & -- \\
Base & vision & legal & 0/10 & 103.4 & 0/519 & -- \\
Base & oracle & raw & 0/10 & 3.9 & 10/27 & -- \\
Base & oracle & syntax & 0/10 & 4.3 & 10/29 & -- \\
Base & oracle & legal & 0/10 & 103.5 & 0/520 & -- \\
20k mixed & vision & raw & 0/10 & 1.9 & 10/17 & -- \\
20k mixed & vision & syntax & 0/10 & 2.5 & 10/20 & -- \\
20k mixed & vision & legal & 0/10 & 102.7 & 0/516 & -- \\
20k mixed & oracle & raw & 0/10 & 2.5 & 10/20 & -- \\
20k mixed & oracle & syntax & 0/10 & 2.7 & 10/21 & -- \\
20k mixed & oracle & legal & 0/10 & 103.3 & 0/519 & -- \\

\bottomrule
\end{tabular}
\caption{\textbf{Only the legal-move trie keeps games going.} Matched action controls, ten episodes per row. All
trajectories are replay-verified. Unscored rows have no win-rate estimate.}
\label{tab:repair-play}
\end{table}

All 120 repair episodes remain incomplete. The 40 legal-mask episodes
have no illegal proposals and reach the time cap. The models never pass.
KataGo passes six times, all against the base model with vision input. Legal masking lengthens execution
but does not establish stronger play (Figure~\ref{fig:app-repair}). Recognition under the two renderers is
tested separately in Appendix~\ref{sec:visual-extension}.

\FloatBarrier
\section{Visual Stress Tests}
\label{sec:visual-extension}

\subsection{Marker shape and rendering perturbations}
On 120 training-disjoint development games, the base, 20k mixed adapter and
InternVL-4B receive paired full-board images with absent, dot, square or
triangle markers. Geometry, stones and labels are held fixed. The shared
prompt specifies each shape and asks for presence and coordinate;
absence requires \texttt{false/null}, not PASS. This is a new schema and
does not replace the original marker-localization task.

\begin{table}[!htbp]
\centering\small
\begin{tabular}{lrrrr}
\toprule
Model & Absent & Dot & Square & Triangle \\
\midrule
Base Qwen & 108/120 & 4/120 & 2/120 & 6/120 \\
20k mixed & 120/120 & 1/120 & 1/120 & 4/120 \\
InternVL-4B & 37/120 & 2/120 & 5/120 & 3/120 \\

\bottomrule
\end{tabular}
\caption{Joint marker presence/localization correctness out of 120
games per condition, including invalid answers as failures.}
\label{tab:extension-marker}
\end{table}

A second panel uses 12 development games and 132 jointly transformed
images, with the original T1/T2/T4 prompts. D4 transforms apply to both
image and reference coordinates. Seven nonidentity transforms, resolution
changes and monochrome rendering test transfer; inverse-output agreement
is distinct from correctness. Native preprocessing can change the effective
resolution, and repeated variants do not add independent games.

\begin{table}[!htbp]
\centering\small
\begin{tabular}{llrrr}
\toprule
Model & Variant & Board EM & Marker acc. & Teacher Hit@5 \\
\midrule
Base Qwen & Control & 0.0 & 25.0 & 0.0 \\
Base Qwen & D4 mean & 0.0 & 20.2 & 0.0 \\
Base Qwen & 384 px & 0.0 & 8.3 & 0.0 \\
Base Qwen & 1024 px & 0.0 & 33.3 & 0.0 \\
Base Qwen & Monochrome & 0.0 & 33.3 & 0.0 \\
20k mixed & Control & 0.0 & 0.0 & 0.0 \\
20k mixed & D4 mean & 1.2 & 0.0 & 6.0 \\
20k mixed & 384 px & 0.0 & 0.0 & 16.7 \\
20k mixed & 1024 px & 0.0 & 0.0 & 8.3 \\
20k mixed & Monochrome & 0.0 & 0.0 & 8.3 \\
InternVL-4B & Control & 0.0 & 8.3 & 0.0 \\
InternVL-4B & D4 mean & 0.0 & 7.1 & 1.2 \\
InternVL-4B & 384 px & 0.0 & 0.0 & 0.0 \\
InternVL-4B & 1024 px & 0.0 & 0.0 & 0.0 \\
InternVL-4B & Monochrome & 0.0 & 8.3 & 0.0 \\

\bottomrule
\end{tabular}
\caption{Accuracy (\%) on 12 paired games. The control is a newly rendered
768-pixel board, not an original-source image. D4 is the mean over seven
nonidentity transforms. Invalid outputs remain in every denominator.}
\label{tab:extension-robust}
\end{table}

\subsection{Source versus dynamic renderer}
Base and mixed models reconstruct source and dynamic images on all 120
development games. Both styles are reacquired within each model's job with
identical prompts, text tensors, image-token grids and 1,024-token output
limits. This comparison changes rendering as a bundle; it does not isolate
the effects of marker style, margins or individual graphic parameters.

\begin{table}[!htbp]
\centering\small
\begin{tabular}{llrrr}
\toprule
Model & Renderer & Schema valid & Exact board & Cell accuracy (\%) \\
\midrule
Base & source & 20/120 & 0/120 & 4.29 \\
Base & dynamic & 17/120 & 0/120 & 3.50 \\
20k mixed & source & 118/120 & 85/120 & 98.04 \\
20k mixed & dynamic & 91/120 & 0/120 & 66.38 \\

\bottomrule
\end{tabular}
\caption{Matched recognition on 120 games. Invalid boards receive zero
cell credit. The mixed source-minus-dynamic BoardEM difference is 70.83
percentage points, with descriptive 95\% interval [62.50,79.17].}
\label{tab:repair-interface}
\end{table}

The mixed model's 85/120 versus 0/120 exact-board counts show a substantial
interface-transfer failure. These are paired development probes, not new
hidden test games or an identified attention mechanism.

\FloatBarrier
\section{Replication, Direct Update Supervision, and Teacher Sensitivity}
\label{app:rebuttal}
This appendix details the multi-seed replication, direct update supervision,
1,000-game and palette-transfer evaluations, gateway closed-loop probe,
strong-policy test, and higher-search teacher sensitivity analyses summarized
in Section~\ref{sec:rebuttal-main}. All experiments use the scoring rules of
the main text: invalid answers fail, no answer is repaired, and intervals are
95\% percentile intervals from 10,000 source-game resamples.

\subsection{Three training seeds}
Every arm and cohort was retrained with seeds 43 and 44 (28 new adapters), keeping data order, recipe and checkpoint rule fixed, and evaluated on all 300 games (2,400 answers each); Figure~\ref{fig:rebuttal-seeds-main} visualizes all cohorts and Table~\ref{tab:rebuttal-seeds} summarizes the 20k arms.
\begin{table}[!ht]\centering\small\setlength{\tabcolsep}{4pt}
\begin{tabular}{llll}\toprule
Arm (20k) & Exact board, \% (seeds 42/43/44) & Image Hit@5, \% (seeds) & Hit@5 mean $\pm$ SD \\\midrule
Board-only B2 & 47.00/48.33/46.33 & 1.33/1.33/1.33 & $1.33\pm0.00$ \\
Mixed B3 & 69.33/71.00/73.33 & 13.67/12.00/12.67 & $12.78\pm0.84$ \\
Engine B1-E & 0.00/0.00/0.00 & 13.00/14.67/13.67 & $13.78\pm0.84$ \\
Engine B1-U & 0.00/0.00/0.00 & 12.33/13.67/12.00 & $12.67\pm0.88$ \\
Token control B1-T & 0.00/0.00/0.00 & 13.67/12.67/10.33 & $12.22\pm1.71$ \\
\bottomrule\end{tabular}
\caption{20k arms over three seeds. SD is the sample SD across seeds.}
\label{tab:rebuttal-seeds}\end{table}
The paired mixed-minus-token-control image Hit@5 difference is +0.00 [-4.67, 4.67], -0.67 [-5.33, 3.67] and +2.33 [-2.00, 6.67] percentage points for seeds 42, 43 and 44. Every interval contains zero, while exact board reading differs by about 70 points in every seed. These game-resampling intervals are conditional on each checkpoint and are reported separately from the seed SD.

\subsection{Direct supervision of state updates}
The original adapters were never trained on transitions. We therefore trained update adapters on 8,000 windows from 400 training games (prompt: previous board plus intervening moves; target: next board), either from the base model (U-base) or continuing the 20k mixed adapter (U-mixed), each with three seeds (500 steps, LoRA, no truncation). Test windows come from disjoint games: 600 representative windows (120 games), 240 capture/ko-enriched windows (102 games; 80 single-capture, 80 multi-capture, 40 ko, 40 controls) and the original 60. Frozen base and mixed models are rerun as controls. Syntax-only decoding forces 19 rows of 19 valid characters only (Figure~\ref{fig:rebuttal-update-main} and Table~\ref{tab:rebuttal-update}).
\begin{table}[!ht]\centering\small\setlength{\tabcolsep}{3pt}
\begin{tabular}{lllll}\toprule
Model & Exact, rep. 600 & Exact, enriched 240 & Changed cells, rep. & Unchanged cells, rep. \\\midrule
Base (frozen) & 0.00 & 0.00 & 0.00 & 100.00 \\
Mixed (frozen) & 0.00 & 0.00 & 3.23 & 92.55 \\
U-base (3 seeds) & 0.61$\pm$0.25 & 0.00$\pm$0.00 & 1.44$\pm$0.04 & 99.31$\pm$0.04 \\
U-mixed (3 seeds) & 1.11$\pm$0.35 & 0.14$\pm$0.24 & 1.20$\pm$0.36 & 99.66$\pm$0.06 \\
\bottomrule\end{tabular}
\caption{Direct update supervision (\%, syntax-only decoding; raw decoding differs by at most 0.06 points in exactness).}
\label{tab:rebuttal-update}\end{table}
Direct supervision raises exact updates only to about 1\% and leaves changed cells near 1\%. Training mostly teaches the model to keep unchanged cells and to copy the previous board, not to apply the move. On 800 held-out windows from the training distribution, exactness is 0.25\% for every U-base seed and 0.38--1.13\% for U-mixed, so the failure is not explained by a train/test shift. On the 120-case history/rule panel (30 natural ko parents and 30 constructed variants of one self-capture motif, each with a legal and an illegal case), U-mixed rejects every candidate and no model gets both cases of any parent right.

\subsection{1,000 additional games and rendering styles}
We froze one position from each of 1,000 further games, reserved from unused parts of the training-source pool and excluded from all earlier training and evaluation (also under D4 symmetries). A 120-game panel renders each position in the training palette, a line-art palette and a high-contrast palette with identical geometry.
\begin{table}[!ht]\centering\small\setlength{\tabcolsep}{3pt}
\begin{tabular}{llll}\toprule
Model & Exact board (1,000) & Image Hit@5 (1,000) & Board: train / line-art / high-contrast (120) \\\midrule
Base & 0.0 [0.0, 0.0] & 0.2 [0.0, 0.5] & 0/0/0 \\
Board-only B2 & $44.1\pm0.7$ & $0.2\pm0.0$ & 53/0/0 \\
Mixed B3 & $72.2\pm0.9$ & $10.0\pm0.3$ & 87/0/1 \\
Token control B1-T & $0.0\pm0.0$ & $12.4\pm0.3$ & 0/0/0 \\
\bottomrule\end{tabular}
\caption{Fresh 1,000-game panel and style panel (exact boards out of 120). Adapters: mean $\pm$ SD over seeds 42/43/44 (\%); style counts are seed means out of 120 rounded to the nearest integer. The base model copies the prompt example on every decision input, so its Hit@5 reflects the interface, not a decision.}
\label{tab:rebuttal-fresh}\end{table}
The main pattern replicates on 1,000 new games: the mixed adapter reads most boards exactly but does not exceed the token control on Hit@5. Its paired difference is -2.3 [-4.6, 0.0], -1.9 [-4.3, 0.5], -2.9 [-5.2, -0.7] points for seeds 42/43/44, so on this larger panel the mixed adapter is, if anything, slightly worse (one interval excludes zero). On the same 120 games, B3 reconstructs 89/86/85 boards in the training palette, 0/0/0 in line art and 1/2/1 in high contrast (seeds 42/43/44). The corresponding Hit@5 counts are 10/12/10, 11/11/10 and 9/9/10. All six paired 95\% intervals for the Hit@5 differences from the training palette include zero.

\subsection{Closed-loop play with a gateway model}
To test whether non-completion is specific to the 4B checkpoints, we ran gemini-3.8-flash, accessed through a third-party API relay (backend identity not independently verified), in the closed-loop protocol of the matched-decoding panel (1,200 s, 128 calls, 256 plies per episode). A disjoint 13-request probe preceded the study: the model read coordinates from images correctly, but the provider's JSON-schema enum was not enforced, so the coordinate and legal-move conditions list the allowed moves in the prompt. This is text-list assistance, not token masking, and is not equivalent to the local trie. The relay counts hidden reasoning in completion tokens and ignores the cap, so the per-call limit is 512 and overruns are recorded rather than failed. For cost we ran the first two of the five starts in the frozen plan order (24 episodes: two colors, vision or oracle state, three conditions).
No episode finished. 7 ended on an illegal move and 6 on an answer that violated the output format (mostly a correct JSON object wrapped in a markdown code fence, which strict scoring rejects as for every other model). The remaining 11 ended on a 120-second relay timeout; these are censored operational stops, not model failures. The longest episodes were oracle state with the legal-move list (22 and 47 accepted plies). With only two starts we report counts rather than intervals. The result is consistent with the main text but does not show that stronger models cannot complete games under other interfaces or budgets. All 24 episode transcripts (exact prompts, board inputs, raw replies and scoring records) are included in the public release.

\subsection{A strong fixed policy on predicted boards}
A weak downstream policy could hide a benefit of better perception. We therefore hold a strong policy fixed, KataGo b18 with 4,096 visits (Tromp--Taylor, komi 7.5), and give it either the true board or the board reconstructed from the image by the 20k board-only (B2) or mixed (B3) adapter on all 300 games. The policy sees only the board and side to move; each selected move is checked against the true history and scored with an equal-budget root-restricted search. A move is acceptable if it is legal and within two points of the reference move. Reconstructions that cannot be set up as a legal position (B2: 16 invalid, 32 with a zero-liberty group; B3: 7 and 19) stay in the denominator as failures.
\begin{table}[!ht]\centering\small\setlength{\tabcolsep}{4pt}
\begin{tabular}{llll}\toprule
Board given to KataGo & Acceptable move & Hit@5 & Legal in true state \\\midrule
True board & 100.0 [100.0, 100.0] & 98.7 [97.3, 99.7] & 100.0 [100.0, 100.0] \\
Mixed B3 reading & 82.7 [79.0, 86.3] & 79.3 [75.3, 83.3] & 89.3 [86.0, 92.3] \\
Board-only B2 reading & 71.0 [66.3, 75.7] & 66.3 [61.7, 71.0] & 80.7 [76.7, 84.7] \\
\bottomrule\end{tabular}
\caption{Strong fixed policy on true versus predicted boards (\%, 300 games, [95\% CI], stratified paired bootstrap).}
\label{tab:rebuttal-policy}\end{table}
With a strong policy, better reading does translate into better moves: B3 minus B2 is +11.7 [7.3, 16.0] points in acceptable moves and +13.0 [8.3, 17.7] in Hit@5, and both remain below the true board (-17.3 [-21.0, -13.7] for B3). Every exactly read board yields an acceptable move. The reconstructed boards are useful to a specialist policy on these 300 development-exposed games. Since the adapters answer the board and move queries independently, this test cannot reveal how they use board information when choosing moves.

\subsection{Fresh engine references on previously evaluated games}
We froze a phase- and side-balanced subset of 120 distinct games from the original benchmark before the new engine searches, reusing all saved model answers. This is a nonblind teacher-sensitivity subset, not a new held-out model test. Fresh 64- and 4,096-visit searches use KataGo v1.18.1 with the original network and a fixed current CUDA configuration. The historical executable and configuration could not be verified: historical-versus-fresh comparisons combine runtime/configuration and search-budget changes. The fresh-budget comparison holds the current network, backend and configuration fixed; internal engine randomness still precludes a claim of bitwise rerun equivalence.
\begin{table}[!ht]
\centering\small\setlength{\tabcolsep}{4pt}
\begin{tabular}{lrrrr}
\toprule
Saved model & 64: Hit@1 & 64: Hit@5 & 4,096: Hit@1 & 4,096: Hit@5 \\
\midrule
Base (B0) & 0 & 0 & 0 & 1 \\
2k B1-E & 4 & 11 & 5 & 12 \\
2k B1-U & 5 & 12 & 6 & 13 \\
2k B2 & 0 & 0 & 0 & 1 \\
2k B3 & 9 & 14 & 10 & 15 \\
8k B1-E & 6 & 14 & 6 & 16 \\
8k B1-U & 8 & 15 & 7 & 16 \\
8k B2 & 0 & 0 & 0 & 1 \\
8k B3 & 6 & 10 & 5 & 11 \\
8k B1-T & 11 & 18 & 8 & 21 \\
20k B1-E & 12 & 18 & 9 & 19 \\
20k B1-U & 12 & 17 & 9 & 19 \\
20k B2 & 0 & 0 & 0 & 1 \\
20k B3 & 11 & 17 & 11 & 20 \\
20k B1-T & 13 & 19 & 10 & 20 \\
Gemini & 19 & 43 & 15 & 45 \\
\bottomrule
\end{tabular}
\caption{All 16 retained models; each entry is a strict success count out of 120. Hit@1 matches the preferred action; Hit@5 tests membership in the returned list of at most five actions. All local adapters use seed 42. B1-E is engine-only, B1-U is optimizer-update-matched engine-only, B1-T is target-token-matched engine-only, B2 is board-only, and B3 mixes board and engine supervision. Size prefixes retain the original training-set labels.}
\label{tab:completed-all16}
\end{table}

\begin{table}[!ht]
\centering\small\setlength{\tabcolsep}{4pt}
\begin{tabular}{lrrrrrr}
\toprule
Visits & 1 move & 2 moves & 3 moves & 4 moves & 5 moves & Mean length \\
\midrule
64 & 10 & 12 & 14 & 19 & 65 & 3.975 \\
4,096 & 1 & 4 & 3 & 4 & 108 & 4.783 \\
\bottomrule
\end{tabular}
\caption{Returned-shortlist coverage on the same 120 roots. Changing the candidate-set size can change Hit@5 without changing any model answer.}
\label{tab:completed-shortlist}
\end{table}

The fresh teachers agree on their preferred move for 85/120 roots ($70.83\;[62.50,\,78.33]$\%). Shortlist coverage changes materially; available-top-five agreement is neither exact optimality nor measured playing strength. The full table is reported without selecting favorable arms. Fine point rankings can change and do not demonstrate a strict ordering of nearby adapters.

\subsection{Equal-budget action quality and paired comparison}
For the prespecified base, mixed, token-control and Gemini arms, every schema-valid legal selected action receives a separate 4,096-visit root-restricted search, including actions outside the unrestricted shortlist. The unrestricted preferred action is re-evaluated with the same forced-root budget. Identical state/action pairs share a query. Root history, player, rules and komi are retained; the restriction applies only at the root (\texttt{untilDepth=1}). Completed receipts verify equal requested root budgets.

Let $S(s,a)$ and $W(s,a)$ denote mover-relative forced-search score and win probability, and let $a_{\rm ref}$ be the fresh unrestricted preferred move. We report signed gaps $G_S=S(s,a_{\rm ref})-S(s,a)$ and $G_W=100[W(s,a_{\rm ref})-W(s,a)]$. Negative gaps are retained because the finite-search reference need not be optimal. These quantities are not optimal-action regret, Elo, or observed game outcomes. The unconditional acceptable-action indicator requires a valid legal answer and $G_S\leq2$ Go points; invalid and illegal answers remain failures.
\begin{table}[!ht]
\centering\small\setlength{\tabcolsep}{4pt}
\begin{tabular}{lrrrr}
\toprule
Saved model & Legal & Gap $\leq2$ & Score gap [CI] & Win-prob. gap, pp [CI] \\
\midrule
Base (B0) & 26/120 & 7/120 & $5.68\;[3.98,\,7.60]$ & $25.75\;[16.93,\,34.95]$ \\
20k B3 & 69/120 & 28/120 & $4.99\;[3.82,\,6.17]$ & $20.33\;[14.49,\,26.55]$ \\
20k B1-T & 76/120 & 32/120 & $5.49\;[4.11,\,7.13]$ & $17.01\;[12.21,\,22.13]$ \\
Gemini & 113/120 & 54/120 & $5.53\;[4.10,\,7.16]$ & $18.57\;[14.29,\,23.08]$ \\
\bottomrule
\end{tabular}
\caption{Equal-budget forced-action quality. Legal and within-two-point counts use all 120 games; invalid and illegal answers fail the latter. Continuous gaps use only each arm's legal subset, whose denominator is shown in the Legal column. Marginal conditional means therefore cannot rank arms with different coverage.}
\label{tab:completed-quality}
\end{table}

\begin{table}[!ht]
\centering\small\setlength{\tabcolsep}{4pt}
\begin{tabular}{lrr}
\toprule
Endpoint & Paired games & B3 minus B1-T [CI] \\
\midrule
Hit@5 (pp) & 120 & $0.00\;[-7.50,\,7.50]$ \\
Gap $\leq2$ rate (pp) & 120 & $-3.33\;[-10.83,\,4.17]$ \\
Signed score gap (points) & 53 & $0.48\;[-0.59,\,1.57]$ \\
Signed win-probability gap (pp) & 53 & $3.39\;[-2.50,\,10.05]$ \\
\bottomrule
\end{tabular}
\caption{Paired mixed-versus-token-control comparisons at the higher fresh budget. Binary contrasts use every game; continuous contrasts use the common-legal intersection. A positive B3-minus-B1-T binary rate favors B3; a positive signed-gap difference means worse action quality for B3.}
\label{tab:completed-paired}
\end{table}

Engine-subset intervals use 10,000 paired source-game resamples stratified by phase and side. The same draws are used across models, reference budgets and paired contrasts; conditional quality intervals retain the corresponding legal coverage. The paired results do not establish a mixed-adapter quality advantage, but their uncertainty also does not establish equivalence. Continuous gaps and unconditional usability rates answer different questions and must be read together.

\subsection{Nested search ladder and limits}
The prespecified 24-game subset adds 1,024 and 16,384 visits to the same roots. For the four quality arms, observed Hit@5 counts are unchanged between the two highest rungs, while Hit@1 changes. This small, nested check does not certify search convergence or population-level insensitivity; unchanged empirical counts can yield degenerate bootstrap change intervals.
\begin{table}[!ht]
\centering\small\setlength{\tabcolsep}{4pt}
\begin{tabular}{lrrrr}
\toprule
Saved model & 64 & 1,024 & 4,096 & 16,384 \\
\midrule
Base (B0) & (0, 0) & (0, 0) & (0, 0) & (0, 0) \\
20k B3 & (2, 3) & (2, 4) & (2, 4) & (1, 4) \\
20k B1-T & (4, 6) & (4, 7) & (4, 6) & (3, 6) \\
Gemini & (2, 8) & (2, 8) & (4, 8) & (3, 8) \\
\bottomrule
\end{tabular}
\caption{Nested ladder: each cell is (Hit@1 count, Hit@5 count), each out of 24. These games are contained in the main cohort; the ladder is not independent confirmation.}
\label{tab:completed-nested}
\end{table}

The original benchmark and its engine subsets are kept separate. All uncertainties here condition on saved checkpoints and answers; no completed multi-seed population claim is made.

\end{document}